\documentclass[10pt,twocolumn,letterpaper]{article}

\usepackage{cvpr}              

\usepackage{amsmath,amsfonts,bm,mathtools,amsthm}

\let\latexRightQuote\rq
\renewcommand{\rq}{\ifmmode\textnormal{q}\else\latexRightQuote\fi}

\newcommand{\va}{{\bm{a}}}

\let\cvprTextVs\vs
\renewcommand{\vs}{\ifmmode\bm{s}\else\cvprTextVs\fi}

\newcommand{\vv}{{\bm{v}}}

\DeclareMathAlphabet{\mathsfit}{\encodingdefault}{\sfdefault}{m}{sl}
\SetMathAlphabet{\mathsfit}{bold}{\encodingdefault}{\sfdefault}{bx}{n}

\newcommand{\R}{\mathbb{R}}

\DeclareMathOperator*{\argmin}{arg\,min}

\newtheorem{assumption}{Assumption}
\newtheorem{lemma}{Lemma}[section]
\newtheorem{corollary}[lemma]{Corollary}
\newtheorem{proposition}[lemma]{Proposition}
\AtEndPreamble{%
  \crefname{assumption}{Assumption}{Assumptions}%
  \Crefname{assumption}{Assumption}{Assumptions}%
  \crefname{lemma}{Lemma}{Lemmas}%
  \Crefname{lemma}{Lemma}{Lemmas}%
  \crefname{corollary}{Corollary}{Corollaries}%
  \Crefname{corollary}{Corollary}{Corollaries}%
  \crefname{proposition}{Proposition}{Propositions}%
  \Crefname{proposition}{Proposition}{Propositions}%
}

\usepackage{xcolor}

\definecolor{cvprblue}{rgb}{0.21,0.49,0.74}
\usepackage[pagebackref,breaklinks,colorlinks,hypertexnames=false,allcolors=cvprblue]{hyperref}

\def\confName{CVPR}
\def\confYear{2027}

\title{BasisFlow: Accelerating Flow Matching Model via Global Temporal-Basis Distillation}

\author{
Yunxiang Liu$^{1}$ \quad
Shuai Fu$^{1}$ \quad
Zicheng Duan$^{1}$ \quad
Yiping Ji$^{1}$\\
Chang Dong$^{1}$ \quad
Lishan Yang$^{1}$ \quad
Lin Xiu$^{2}$ \quad
Johan Verjans$^{1}$ \quad
Zhibin Liao$^{1}$ \\[0.5em]
$^{1}$Australian Institute for Machine Learning (AIML),
Adelaide University\\
$^{2}$Shanghai Jiao Tong University\\[0.3em]
{\tt\small
\{yunxiang.liu, johan.verjans, zhibin.liao\}@adelaide.edu.au}\\[0.4em]
{\normalsize\url{https://iclaude1998.github.io/Basis-Flow}}
}

\begin{document}
\maketitle
\begin{abstract}
Few-step flow-based generative models typically distill a teacher model into a student that predicts a shortcut towards denoised data. However, the misalignment between the teacher and student models' trajectories leads to quality degradation of the distilled student model. In this paper, we propose basisflow, a distillation framework that comes from the analytic expression of the teacher trajectory. Our key observation is that teacher velocity residuals, obtained by subtracting each trajectory’s initial velocity, admit an accurate low-rank temporal representation. Using uncentered temporal principal component analysis (PCA), we extract a compact basis defined over the entire flow-matching trajectory which shared across samples. Together with the initial velocity and trajectory coefficients, this basis provides an analytic velocity approximation that can be integrated to reconstruct latent states at arbitrary times. BasisFlow trains a few-step student to predict these trajectory parameters and update its estimates across successive evaluations, using a multi-interval equation loss and image-level adversarial supervision. Experiments on LAION-Aesthetic and COCO 2014 demonstrate that our framework is comparable to state-of-the-art (SOTA) methods with less inference time.
\end{abstract}    
\section{Introduction}
\label{sec:intro}
\begin{figure*}[t]
    \centering
    \includegraphics[width=\textwidth]{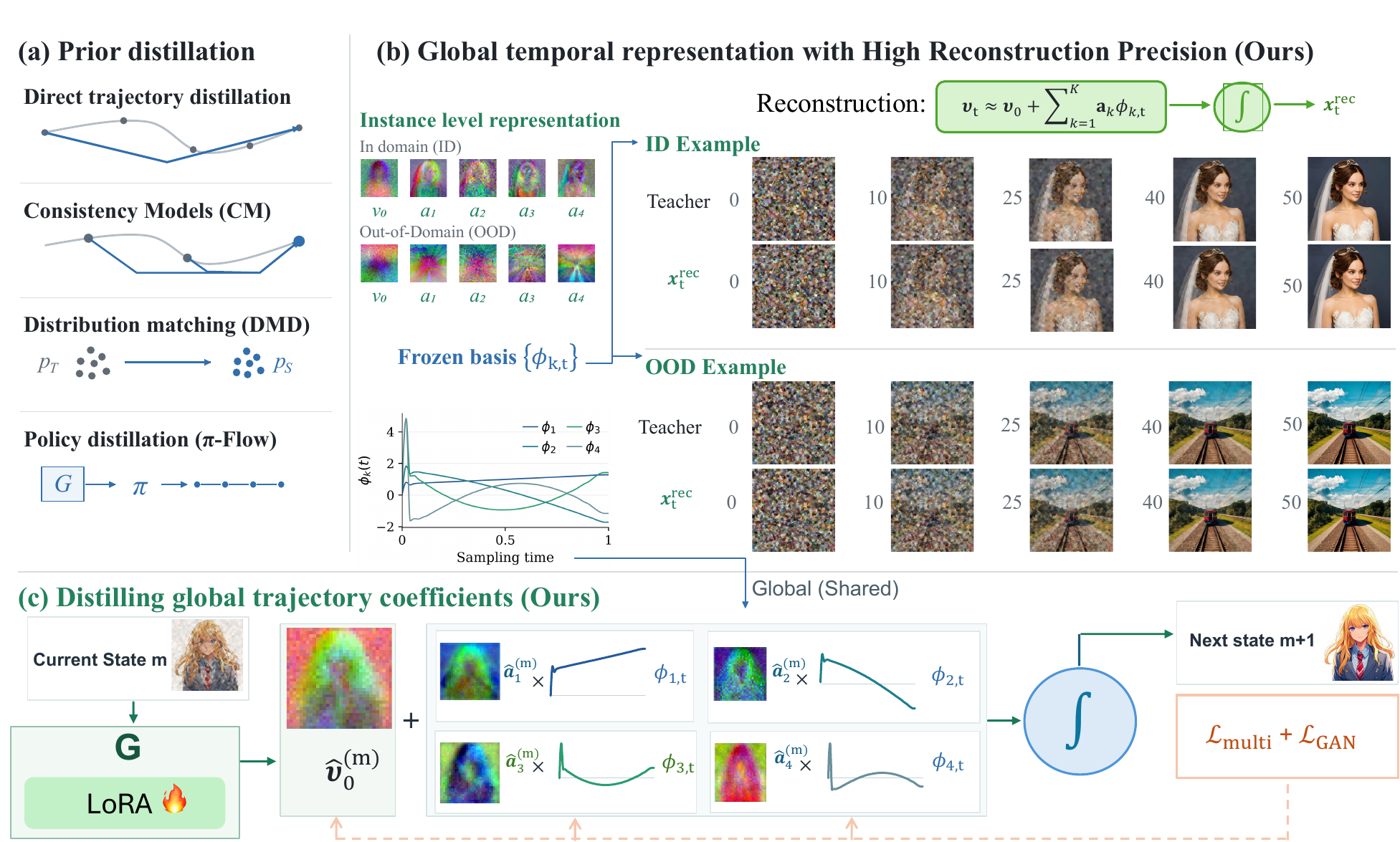}
    \caption {
        Comparison between the conventional distillation methods and the BasisFlow proposed by us. 
        (a) The conventional distillation methods, such as trajectory distillation, consistency model, score matching, and $\pi$-flow, distill the shortcut path directly through curriculum learning, endpoint consistency, score matching between distributions of teacher $P_T$ and student $P_S$ or learn an iterative policy $\pi$ that doesn't match the teacher trajectory. 
        (b) BasisFlow learns a low-dimensional representation for each sample–prompt pair in a global basis $\phi_{k, t}$ extracted from the teacher’s velocity field via PCA, thus enabling more accurate approximation of the teacher’s trajectories $\bm x_{t}^{\operatorname{rec}}$. (c) Inputting the latent and condition $\bm c$ (not shown on the figure) at $m_{th}$ step, we use the combination of multi-interval equation loss ($\mathcal L_{\operatorname{multi}}$) with GAN loss ($\mathcal L_{\operatorname{GAN}}$) to teach the student (G) to learn the production and refinement of trajectory coefficients $\hat{\bm a}_k^{(m)}$, $\hat{\bm v}_0^{(m)}$ under the global basis $\phi_{k,t}$ (Please see the \cref{method:distillation-trajectory-basis} for details).
    }
    \label{fig:overview}
\end{figure*}

Flow matching technology \cite{ho2020denoising, song2020score, lipman2022flow} has dominated diffusion-based visual generation models due to faster generation speed without quality degradation, which is brought by the velocity target induced by linear interpolation. However, they still require a substantial number of function evaluations (NFEs) for reliable sampling.

To reduce the inference cost, several acceleration paradigms have been proposed to solve the problems. Including training-free methods \cite{zheng2023dpm,shaul2024bespoke,pmlr-v235-shaul24a,zhao2024flowturbo,wang2025differentiable,tan2026stork,ma2024deepcache,liu2025timestep,haghighi2026sencache}. They accelerate sampling without additional training but are hard to reduce the inference time to a very few steps. To further accelerate sampling, prior work distills pretrained diffusion and flow-matching models into students that generate samples with only one or a few network evaluations. Progressive trajectory distillation \cite{salimans2022progressive,liu2023instaflow,liu2023rectifiedflow} compresses the teacher steps into a few student updates with several successive rounds of distillation, which is training-costly. Consistency distillation \cite{song2023consistency,luo2023latent,kim2024consistency,wang2024phased,lu2410simplifying} trains a student to predict the same endpoint from any states, which is difficult to optimize due to the high-variance gradients produced from training loss during the early training stage. Distribution-matching \cite{yin2024one,yin2024improved,ge2026senseflow,zhao2026mean} trains a student model to match the teacher model's output distribution with the assistance of training an auxiliary network that tracks the evolution of the student score. This is risky, as it can lead to a biased generator when the optimization of the auxiliary network lags behind. Recently, Policy distillation~\cite{chen2026pi} uses a single student evaluation to predict a velocity policy, which is numerically integrated over successive substeps. Although each policy evaluation is inexpensive, reconstructing the trajectory still requires sequential numerical integration.
\cite{gatmiry2026high}

The previous works raise a problem: does any property exist in the teacher's trajectories that we can exploit to derive an analytic policy to accelerate generation? Prior work finds that individual diffusion trajectories lie close to low-dimensional subspaces in the space of sampling states ($\bm x_t$). For example, Zhou et~al.~\cite{zhou2024fast} exploit this low-rank structure to train a lightweight neural solver, while Chen et al.~\cite{chen2024trajectory} use it to design a sampling schedule. Recently, Gatmiry et al.~\cite{gatmiry2026high} show that the score along a diffusion probability-flow ODE can be approximated by low-degree polynomials on short time windows, yielding a sampler whose iteration complexity is polylogarithmic in the inverse error tolerance. 

Inspired by these results, we study how the teacher’s velocity varies over the full flow-matching trajectories across samples. We observe that after subtracting each trajectory’s initial velocity, the remaining velocities can be accurately approximated by a small number of temporal basis functions shared across trajectories. We extract the basis by applying the uncentered weighted temporal PCA to a small set of teacher trajectories along the temporal dimension $t$. As the consequence, the velocity at any time on $i_{th}$ trajectory can be expressed as:

\begin{equation}
\label{eq:core-equation}
\bm v^i_t \approx \bm v^i_0 + \sum_{k=1}^{K}\bm a_k^i\phi_{k, t}, \qquad \phi_{k, 0}=0,
\end{equation}

Where $\bm v^i_t  \in \mathbb R^D$ is the teacher velocity along the trajectory $(i)$, $\phi_{k, t}$ is a scalar basis function shared across the trajectories over the entire sampling interval (called Global). And $\bm a_k^i \in \mathbb R^D$ is a trajectory coefficient determined by input conditions (noise and text prompts) of model. We theoretical prove that among all shared temporal subspaces of dimension (K), the subspace spanned by the leading K modes of population temporal PCA minimizes the expected weighted squared reconstruction error for the velocity residuals over the full sampling interval. Furthermore, under the global basis, we derive an exponentially decaying upper bound on this error as K increases.  

The \cref{eq:core-equation} motivates BasisFlow, a distillation method in which the student predicts the initial velocity and trajectory coefficients for reconstructing the latent at any sampling time using precomputed basis integrals. We train the student to match the teacher’s mean velocities over multiple intervals and use an auxiliary adversarial loss to improve perceptual fidelity. On held-out LAION-Aesthetics prompts and COCO 2014, BasisFlow achieves comparable strong teacher alignment and generation quality with four network evaluations without any further sub-iterations. 

We summarize our contribution as follows:

\begin{itemize}
    \item By utilizing uncentered weighted temporal PCA, we extract a compact basis shared by teacher velocity residuals, enabling accurate reconstruction of entire latent trajectories from initial velocities and trajectory coefficients.
    \item Based on the observation, we propose BasisFlow, a student distillation framework which predict the initial velocity and trajectory coefficients supervised by teacher interval mean velocities with an auxiliary adversarial loss under the global basis, enabling direct latent reconstruction at any sampling time using precomputed basis integrals.
    \item We prove that population temporal PCA is optimal for weighted reconstruction at fixed rank and derive an exponentially decaying error bound under temporal regularity assumptions. Experiments show our method achieves comparable performance to SOTA methods with less inference time in LAION-Aesthetic and COCO 2014 datasets.
    
\end{itemize}

\section{Related Works}
\label{sec:relat}

\paragraph{Accelerating the Diffusion Model}
Accelerating diffusion model inference is an is a major research focus in image generation models. The training-free methods propose Fast solvers~\cite{zheng2023dpm,shaul2024bespoke,zhao2024flowturbo}
and feature caching~\cite{ma2024deepcache,liu2025timestep,haghighi2026sencache} reduce the
cost of diffusion inference with little or no additional training.
Distillation can further reduce the number of network evaluations
by training a few-step student from a multi-step teacher. Trajectory-based distillation progressively compresses the deterministic sampling dynamics of a pretrained teacher \cite{salimans2022progressive}. Consistency-based methods learn mappings of intermediate points on the trajectory to the same endpoint or arbitrary points along the trajectory \cite{song2023consistency,luo2023latent,kim2024consistency,wang2024phased,lu2410simplifying,sabour2506align}. 
Distribution-matching and score-based methods instead align the output distribution of the 
student with that of a pretrained diffusion teacher  \cite{yin2024one,yin2024improved,lu2025adversarial,luo2503learning,ge2026senseflow,fan2025phased}, and \cite{liu2023rectifiedflow,liu2023instaflow,dao2025self} transform iterative sampling into an approximately point-to-point transport process from noise to data. Adversarial distillation introduces discriminative objectives to enhance the fidelity of students \cite{sauer2024fast,sauer2024adversarial,lin2024sdxl,luo2025you}.  More recently, distillation shifted toward hybrid methods for distilling larger generation models  \cite{chen2025sana,chadebec2025flash,ge2026senseflow,gu2026anyflow}. Furthermore, a policy-based distillation method, $\pi$-Flow~\cite{chen2026pi} predicts network-free velocity policies that support multiple ODE integration substeps per student network evaluation. It trains these policies through on-policy imitation, matching teacher velocities at states visited by policy-generated trajectories. Compare with them, BasisFlow learns a fixed temporal PCA basis shared across samples over the full sampling interval and distills the trajectory-specific initial velocity and coefficient vectors, enabling latent-state reconstruction through precomputed basis integrals.

\paragraph{Low-rank Property of Diffusion Trajectory.}
Several works have observed that the diffusion trajectory exhibits a low-rank structure, 
and try utilizing this property to accelerate the sampling process. \cite{zhou2024fast}
found that a diffusion trajectory is low-rank via the PCA analysis of sampled points along the trajectory.
This supports training a lightweight predictor to estimate a point on the sampling 
interval, which is equal to the offset of this sampling stride. \cite{chen2024trajectory} also reveals the underlying geometric structures which can be approximated by 2 to 3 orthogonal bases. Thus proposing a unified time scheduler to reduce the sampling steps on the flatter interval of the trajectory. \cite{wang2025differentiable} also utilizes this property to learn a shared coordinate along sample-dependent orthogonal unit bases to correct the directions of recognized timesteps by an adaptive search strategy for low NFE inference. \cite{bai2026hierarchical,berman2026one} implicitly map the nonlinear dynamics of diffusion trajectories into a linear space via a learned Koopman operator, thereby enabling accelerated one-step diffusion sampling. \cite{liu2025reusing,cui2026tc} model the features of future timesteps as a polynomial function of historical ones, and predict them by Taylor expansion / {TC-Pad{\'e} } approximation.


\section{Method}
\label{sec:method}

We propose \textbf{BasisFlow}, which accelerates flow-matching models by predicting trajectory-specific parameters under a shared global temporal basis. Motivated by the compact temporal structure of teacher velocity residuals, we extract this basis through weighted temporal PCA and reconstruct the velocities at every single point of trajectories following \cref{eq:core-equation}, and integrate it for generating the image. Then evaluate reconstruction accuracy by mean relative error (MRE) and peak signal-to-noise ratio (PSNR), and assess cross-domain generalization through principal angles and reconstruction with bases learned on other domains. Finally, we develop a distillation curriculum combining five-equation supervision with an adversarial loss for few-step generation.



\subsection{Preliminaries}
\label{method:preliminaries}

Let $t\in[0,1]$ denote the interpolation time, where $t=0$ corresponds to the initial noise and $t=1$ to the data. 
A text-conditioned flow-matching teacher model learns the conditional-mean velocity field along the latent interpolation $\bm x_t = t\bm x_1+(1-t)\bm\epsilon$, where $\bm x_t \in \mathbb{R}^D$ and $\bm\epsilon\sim\mathcal N(\bm0,\mathbf{I}_D)$ denotes Gaussian noise~\cite{lipman2022flow}. We apply classifier-free guidance (CFG) \cite{ho2022classifier} to the teacher model to steer the latent generation process towards the text condition:
\begin{equation}
\label{eq:teacher-cfg} 
\begin{aligned} 
\bm v_t := \bm v_{\theta_{\mathcal T}}(\bm x_t,t,\bm c)
={}&(1-\gamma)\bm u_{\theta_{\mathcal T}}(\bm x_t,t,\varnothing)\\
&+\gamma\bm u_{\theta_{\mathcal T}}(\bm x_t,t,\bm c),
\end{aligned}
\end{equation}
where $\bm u_{\theta_{\mathcal T}} \in \mathbb{R}^D$ denotes the velocity field predicted by the teacher model parameterised by $\theta_{\mathcal T}$, $\gamma$ is the fixed CFG scale, and $\bm c$ and $\varnothing$ represent the text and null conditions, respectively.
CFG strengthens the influence of the text condition by amplifying the difference between the conditional and unconditional velocity predictions.

\subsection{Shared Global Temporal Representation}
\label{method:derivation}
\label{method:low-rank}
\label{method:domain-agostic}

\paragraph{Representation and integration.}
We observe that the residual $\bm r_t=\bm v_t-\bm v_0$ can be approximated accurately by predicting a set of trajectory-specific parameters over a set of shared temporal scalar basis $\phi_{k,t}$ which follows \cref{eq:core-equation}: 

where $\{\phi_{k,t}\}_{k=1}^{K}$ are the values of $K$ shared scalar-valued temporal basis functions at time $t$. The basis is learned by weighted temporal PCA from temporal Gram matrices summed across teacher residual trajectories, as described in the basis-extraction paragraph below (\cref{eq:k-optimal-a}). Each $\bm a_k\in\mathbb R^D$ is a trajectory coefficient. With the initial velocity $\bm v_0\in\mathbb R^D$, the representation contains $(K+1)D$ sample-dependent values per trajectory. The low-rank structure lies along the temporal dimension, with the latent dimension $D$ retained. Therefore, we have the latent $\bm x_t$ at time $t$ by taking advantage of Eq.~\ref{eq:core-equation}:

\begin{equation}
\label{eq:global-latent-reconstruction}
\begin{aligned}
\bm x_t
& =
\bm x_0 + \int_0^t \bm v_{t'}dt' \\
& = \bm\epsilon+t\bm v_0 + \sum_{k=1}^K \bm a_k \sum_0^t\phi_{k,t}.
\end{aligned}
\end{equation}
Therefore, predicting the initial velocity and a small set of trajectory coefficients under the shared global temporal basis enables the approximation of latent states throughout the trajectory. The reconstruction accuracy depends on both the basis truncation error and the accuracy of the predicted parameters.

\paragraph{Basis extraction.}
We use uncentered weighted PCA to analyze the velocity residual trajectories. In detail, for an individual teacher trajectory indexed by $n$, let $\bm R^n \in \mathbb R^{T\times D}$ contain residuals $\bm r^n_{t_j}$ at the Euler input times $t_j \in [0, 1]$ indexed by $j \in \{0,\ldots,T-1\}$, \ie, 

\begin{equation}
\label{eq:residual-a}
\mathbf{R}^n_{j,:}=(\bm r^{n}_{t_j})^\top,
\end{equation}
we weight each row by the time duration $\Delta t_j = t_{j+1} - t_j > 0$ thus we have $w_j=\Delta t_j/\sum_{\ell=0}^{T-1}\Delta t_\ell$, $\mathbf{W}=\operatorname{diag}(w_0,\ldots,w_{T-1})$. These weights come from the teacher schedule, which are fixed across samples. For $\bm\Phi\in\mathbb R^{T\times K}$ and $\mathbf{A}^n\in\mathbb R^{K\times D}$, where $\bm\Phi_{jk} = \phi_{k,t_j}$ and $\mathbf{A}^{n}_{k, :} = (\bm a^n_k)^{\top}$, we solve the optimization problem:

\begin{equation}
\label{eq:optimization-a}
\begin{aligned}
\min_{\bm\Phi,\{\bm A^n\}}\quad
&\sum_{n=1}^N\left\|\mathbf{W}^{1/2}(\mathbf{R}^n-\bm\Phi\mathbf{A}^n)\right\|_{\mathrm F}^2\\
\text{s.t.}\quad&\bm\Phi^\top\mathbf{W}\bm\Phi=\bm I_K,
\qquad\bm\Phi_{0,:}=\bm0^\top,
\end{aligned}
\end{equation}
where $\left\| \cdot \right\|_{\mathrm F}$ is the Frobenius norm. Let $\mathbf{G}=\sum_n\mathbf{R}^n(\mathbf{R}^n)^\top$, and let $\mathbf{U}_K$ contain the leading $K$ eigenvectors of $\mathbf{W}^{1/2}\mathbf{G}\mathbf{W}^{1/2}$. So the weighted temporal PCA yields
\begin{equation}
\label{eq:k-optimal-a}
\bm\Phi^\star=\mathbf{W}^{-1/2}\mathbf{U}_K,
\qquad
(\mathbf{A}^n)^\star=(\bm\Phi^\star)^\top\mathbf{W}\mathbf{R}^n.
\end{equation}
Since all residual trajectories vanish at $t=0$, the temporal basis functions associated with positive eigenvalues automatically satisfy $\phi_{k,0}=0$. The full derivation of $\mathbf{\Phi}$ is shown in Appendix~\ref{app:basis-decomposition}.

\subsection{Theoretical Guarantees}
\label{method:why-this-happen}

We analyze the reconstruction optimality and approximation error of the shared temporal basis. Let $w(t) > 0$ be a fixed integrable temporal weight and define $\|\bm f\|_w^2=\int_0^1w(t)\|\bm f(t)\|_2^2\,\mathrm dt$. Then let $(\bm c,\bm \epsilon) \sim \xi$ be the input condition of the model. Let $\bm r_{\xi}$ be the continuous velocity residual.

\paragraph{Reconstruction optimality under the PCA basis.} Assume the velocity residuals $\bm r_{\xi}$ with finite expected energy $E_0=\mathbb E_{\xi}\|\bm r_{\xi}\|_w^2<\infty$. Then for a shared $K$-dimensional subspace $S\subset L^2([0,1],w(t)\,\mathrm dt)$, let $P_S$ apply weighted orthogonal projection to each latent point. The reconstruction error follows:
\begin{equation}
\label{eq:population-optimality-method}
\mathcal E_K:=\min_{\dim S=K}\mathbb E_{\xi}
\|\bm r_{\xi}-P_S\bm r_{\xi}\|_w^2
=\sum_{j>K}\lambda_j,
\end{equation}
where $\lambda_1\geq\lambda_2\geq\cdots\geq0$ are the eigenvalues of the continuous-time operator (continuous version of $\mathbf{W}^{1/2}\mathbf{G}\mathbf{W}^{1/2}$). It indicates the PCA minimizes expected weighted reconstruction error among shared temporal subspaces of the same dimension.





\paragraph{Low-rank approximation.}
We divided the trajectories into $L$ windows $\mathcal T_\ell$ which are fixed. Assume the derivative residuals on every window are bounded. We can then implement the piecewise Taylor polynomials that span all $\mathcal T_\ell$ to define a shared approximation space over the full sampling interval. By PCA optimality, its error bound also applies to $\mathcal E_K$ for $K\geq L$:

\begin{equation}
\label{eq:error-k-epsilion-method}
\begin{aligned}
\mathcal E_K &\leq M^2q^{2\lfloor K/L\rfloor},
\qquad q:=\max_\ell\frac{\Delta\mathcal T_\ell}{\rho_\ell}<1,\\
M^2 &:=\sum_{\ell=1}^L M_\ell^2
             \int_{\mathcal T_\ell} w(t)\,\mathrm dt.
\end{aligned}
\end{equation}

Where $\Delta\mathcal T_\ell$ is the length of window, the constants $M_\ell$ and $\rho_\ell$ are the scale and regularity radius within $\mathcal T_\ell$, and $w(t)$ is
the temporal weight, which is the continuous version of $\mathbf{W}$. With the partition and regularity constants fixed, a basis dimension of $O(\log(1/\varepsilon))$ suffices to achieve $\mathcal E_K\leq\varepsilon^2$ as $\varepsilon\downarrow0$.
Please see in Appendix~\ref{app:it-is-correct} for a detailed derivation.

\subsection{Trajectory-Parameter Distillation}
\label{method:distillation-trajectory-basis}
\label{method:parameter-prediction}

\Cref{method:derivation} extracts the $\bm \Phi$ by analyzing the teacher trajectories. 
According to Eq.~\ref{eq:global-latent-reconstruction}, to predict $\bm x_t$ for each unseen sample, we need to estimate the trajectory-specific parameters $\bm v_0$ and $\bm a_k$. 
To achieve this, we utilize a student network to learn them with the supervision of mean velocities from multiple teacher trajectory intervals and the GAN loss to improve the fidelity.

\begin{figure}[tbp]
\centering
\includegraphics[width=\linewidth]{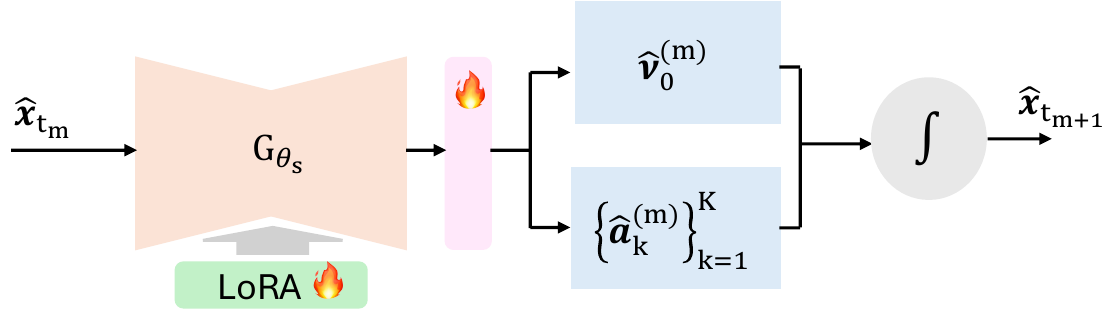}
\caption{Illustration of a student model ($G_{\theta_s}$) with m forward step. Each forward step predicts an initial velocity ($\hat{\bm v}_0$) and trajectory coefficients ($\{ \hat{\bm a_k}\}_{k=1}^K$). Then, integrating them analytically to get the next latent as input.}
\label{fig:forward-process}
\end{figure}

\paragraph{Forward of Student Model.}
The student model's forward step is illustrated in Fig.~\ref{fig:forward-process}.
Let $t_m \in [0, 1]$ denote the student sampling grid for each of $M$ time points, referred to as the \emph{sampling anchor}. Starting from $\hat{\bm x}_{t_0}=\bm\epsilon$, the student network predicts trajectory parameters $\hat{\bm p}^{(m)} = (\hat{\bm v}_0^{(m)},\{\hat{\bm a}_k^{(m)}\}_{k=1}^K)$ at each sampling anchor  $t_m$. The estimated parameters $\hat{\bm p}^{(m)}$ are then used to reconstruct the next latent state $\hat{\bm x}_{t_{m+1}}$ following \cref{eq:global-latent-reconstruction}:
\begin{equation}
\label{eq:student-distillation-method}
\begin{aligned}
\hat{\bm p}^{(m)} & = (\hat{\bm v}_0^{(m)},\{\hat{\bm a}_k^{(m)}\}_{k=1}^K) =G_{\theta_{\mathcal S}}\!\left(
\operatorname{stopgrad}(\hat{\bm x}_{t_m}), \bm c\right),\\
\hat{\bm x}_{m+1}
&= \bm\epsilon+t_{m+1} \cdot \color{black}\hat{\bm v}_0^{(m)}
+ \sum_{k=1}^K \hat{\bm a}_k^{(m)} \sum_0^{t_m} \phi_{k,t_m}.
\end{aligned}
\end{equation}
Here, $G_{\theta_{\mathcal S}}$ denotes the student network parameterized by $\theta_{\mathcal S}$. At each sampling anchor, the student re-estimates the trajectory parameters and reconstructs the next latent state using the fixed basis functions. The \textrm{stopgrad} operation prevents gradients from propagating through the reconstructed latent states across sampling steps, thereby reducing co-adaptation between successive predictions. We adopt $M=4$ by default based on empirical sample-quality comparisons. The student network is initialized from the pretrained teacher, with trainable LoRA adapters and parameter-prediction heads.

\paragraph{Multi-interval Equation Loss.}
To supervise the model's outputs $\hat{\bm p}^{(m)}$, we construct training targets from mean velocities over multiple intervals of the teacher trajectory starting from the original noise. Specifically, using the index $j$:

\begin{equation}
\label{eq:basis-function-sampling-anchors}
\bar{\bm v}_{j}=\frac{\bm x_{t_j}-\bm\epsilon}{t_j},
\qquad \bar\phi_{k,t_j}=\frac{\sum_0^{t_j} \phi_{k,t_j}}{t_j}.
\end{equation}
We define the multi-interval loss by averaging over student sampling anchor indices $m\sim\operatorname{Uniform}\{0,\ldots,M-1\}$:
\begin{equation}
\label{eq:mse-sampling-anchors}
\begin{aligned}
\widehat{\bar{\bm v}}_j^{(m)}
&= \hat{\bm v}_0^{(m)}
   + \sum_{k=1}^K \bar\phi_{k,t_j}\hat{\bm a}_k^{(m)},\\
\mathcal L_{\mathrm{multi}}
&= \mathbb E_m\!\left[
   \sum_{j=1}^J \ell_{\mathrm{vel}}\!\left(
      \widehat{\bar{\bm v}}_j^{(m)},\,\bar{\bm v}_j
   \right)
\right].
\end{aligned}
\end{equation}
In our experiments, we use the combination of squared Euclidean loss and cosine loss as: $\ell_{\mathrm{vel}}(\bm a, \bm b) = \| \bm a- \bm b \|_2^2 - \operatorname{cosine}(\bm a,\bm b)$.

\paragraph{Adversarial supervision.}
On each training iteration, we sample one sampling anchor as Multi-interval Equation Loss does. Then we decode the endpoint image $\bm X_{\mathrm{fake}}^{(m)}$ predicted from $\hat{\bm p}^{(m)}$ using the VAE decoder. Following SenseFlow~\cite{ge2026senseflow}, let the input conditions follows $(\bm c, \bm \epsilon) \sim \bm \xi$, we train a discriminator which inputs real / fake image $\bm X_{real}/\bm X_{fake}$, real-reference features $\bm x_{ref}$, text condition $\bm c$ by hinge loss:


\begin{equation}
\label{eq:gan-discriminator-loss}
\begin{aligned}
\mathcal L_d
={}&\mathbb E_{\bm X_{\mathrm{real}}, \bm x_{ref}, \bm c}
[1-D(\bm X_{\mathrm{real}},\bm x_{ref},\bm c)]_+\\
&+\mathbb E_{\xi, \bm x_{ref}, m}
[1+D(\operatorname{stopgrad}(\bm X_{\mathrm{fake}}^{(m)}),\bm x_{ref},\bm c)]_+.
\end{aligned}
\end{equation}

where $[z]_+=\max(0,z)$. The generator's (student model) learning objective uses the anchor-dependent signal weighting $\alpha_{t_m}$ which follows $\alpha_{t_m} = (t_m - 1)^2$, so that the output from earlier anchor points gains more from GAN loss.

\begin{equation}
\label{eq:gan-generator-loss}
\mathcal L_g=-\mathbb E_{\xi, \bm x_{ref}, m}
\left[\alpha_{t_m} D(\bm X_{\mathrm{fake}}^{(m)},\bm x_{ref},\bm c)\right].
\end{equation}

\paragraph{Training curriculum.}
We first distill the student using only $\mathcal L_{\mathrm{multi}}$, then introduce adversarial supervision with a linear ramp followed by a fixed weight:
\begin{equation}
\label{eq:overall-student-objective}
\mathcal L_{\mathcal S}(q)
=\mathcal L_{\mathrm{multi}}+\lambda_{\mathrm{adv}}(q)\mathcal L_g.
\end{equation}

\section{Experiments}
\label{sec:exp}

\subsection{Experiment Setup}
\label{sec:exp_setup}

\paragraph{Implementation Details.} We initialize the student backbone from pretrained SANA-1.6B~\cite{xie2025sana} with CFG scale $\gamma=4.5$ and train LoRA adapters and a trajectory prediction head with a frozen temporal basis. Unless otherwise specified, the student uses $K=4$ temporal basis functions and four network evaluations (4 NFE). Additional training details are provided in
Appendix~\ref{app:implementation-details}.

\paragraph{Dataset and Benchmarks.} We follow the \cite{zhao2026mean} to distill the model on LAIONaesthetic-6.5+ \cite{schuhmann2022laion}, a subset of LAION-5B containing approximately 625K image--text pairs with English captions and predicted aesthetic scores of at least 6.5. For evaluation, we pick 5,000 images that are not included in the training set. Moreover, like DMD2 \cite{yin2024improved}, we use the 30k prompt from COCO2014 \cite{lin2014microsoft}. 


\paragraph{Evaluation Metrics.} We use FID-T~\cite{heusel2017gans}, KID-T~\cite{binkowski2018demystifying}, and CMMD T~\cite{jayasumana2024rethinking} to compare student and teacher output distributions. LPIPS-T~\cite{zhang2018unreasonable} measures the perceptual distance between student and teacher images generated from the same prompt and initial noise. On COCO 2014, we also report FID against real images. Furthermore, we test the inference speed of the student model on one RTX-5090 GPU and report the result as (ms per image). We report the mean rank of each method's metric ranks within each dataset. We also evaluate Aesthetic Score~\cite{schuhmann2022laion}, PickScore~\cite{kirstain2023pick}, HPSv2~\cite{wu2023human}, ImageReward~\cite{xu2023imagereward}, CLIP Score~\cite{radford2021learning}, VQAScore~\cite{lin2024evaluating}, UnifiedReward~\cite{wang2025unified}, and TerraVis~\cite{fu2026terravis} in Appendix~\ref{app:additional-quantitative-results} provides further quantitative results on beautifulness, human preference, and the consistency between image and text prompts.

\subsection{Emperical Study of the Global Temporal Basis}
\label{sec:orcale-evaluation}
\begin{figure*}[tbp]
\centering
\begin{subfigure}[b]{0.24\linewidth}
\centering
\includegraphics[width=\linewidth]{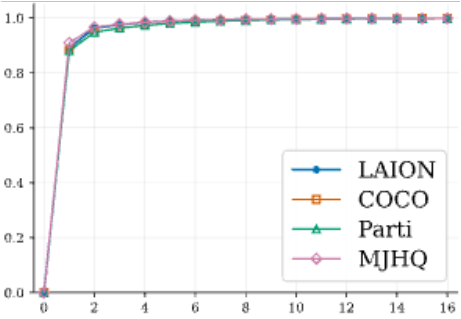}
\caption{Cumulative eigenvalue Ratios.}\label{fig:basis-a}
\end{subfigure}\hfill
\begin{subfigure}[b]{0.24\linewidth}
\centering
\includegraphics[width=\linewidth]{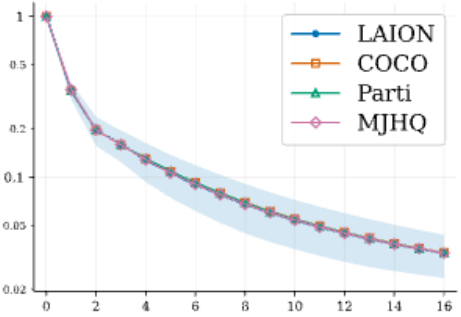}
\caption{Residual MRE.}\label{fig:basis-b}
\end{subfigure}\hfill
\begin{subfigure}[b]{0.24\linewidth}
\centering
\includegraphics[width=\linewidth]{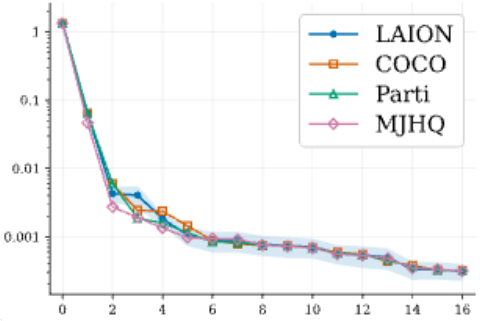}
\caption{Endpoint MRE.}\label{fig:basis-c}
\end{subfigure}\hfill
\begin{subfigure}[b]{0.24\linewidth}
\centering
\includegraphics[width=\linewidth]{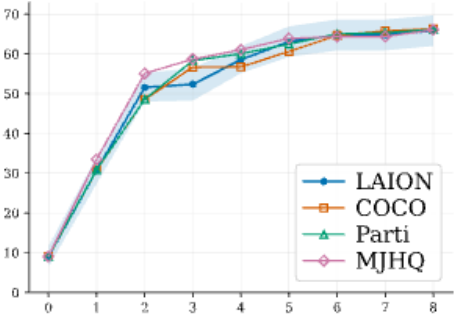}
\caption{Image PSNR.}\label{fig:basis-d}
\end{subfigure}
\caption{Oracle reconstruction under a shared temporal basis. (a) Cumulative eigenvalue ratios of the weighted residual second-moment matrix $\mathbf{W}^{1/2}\mathbf{G}\mathbf{W}^{1/2}$ computed on the fit set. (b) Velocity-residual mean relative error (MRE), averaging $\|\mathbf{R}^i_{\mathrm{rec}}-\mathbf{R}^i\|_{\mathrm F}/\|\mathbf{R}^i\|_{\mathrm F}$ across evaluated trajectories. (c) Endpoint-latent MRE relative to the original Euler rollout. (d) PSNR between images decoded from the original and reconstructed endpoints. The PCA basis is fitted once and frozen for held-out evaluation, and the reconstruction uses coefficients projected from each complete teacher trajectory.}
\label{fig:basis}
\end{figure*}

\paragraph{Evidence for compactness and sharing.}
We collect 6,000 SANA trajectories \cite{xie2025sana} using prompts from 4 datasets: LAIONaesthetic-6.5+ \cite{schuhmann2022laion}, COCO2014~\cite{lin2014microsoft}, PartiPrompts~\cite{yu2022scaling}, and MJHQ30k~\cite{li2024playground} with 50 teacher sampling steps per trajectory. We fit the temporal basis on 5,000 trajectories and keep it fixed. Then we obtain \emph{oracle representations} by projecting each complete held-out velocity residual trajectory onto this fixed basis. As shown in \cref{fig:basis-a}, the first few temporal basis functions capture most of the residual energy, which supports a compact temporal representation shared across trajectories.

Furthermore, we compute the mean relative error of the reconstructed residual and the endpoint latent as well as the peak signal-to-noise ratio (PSNR) of the outcome image on 4 datasets. As \cref{fig:basis-b,fig:basis-c,fig:basis-d} shows, first of all, only a small number of bases $K$ achieve the low reconstruction error and high rebuilt quality. Second,  the four datasets show similar trends in each of the three plots, which suggests that the temporal bases learned from different datasets may span similar subspaces.

\begin{figure*}[tbp]
    \centering
    \begin{subfigure}[t]{0.31\linewidth}
        \vspace{0pt}
        \centering
        \includegraphics[width=\linewidth]{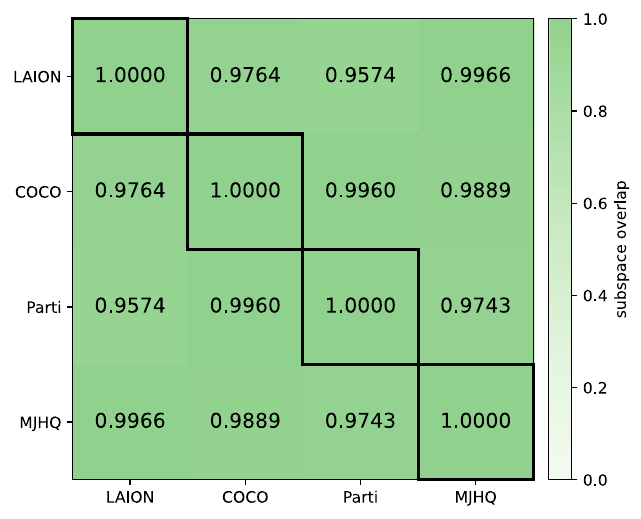}
        \caption{Temporal basis overlap.}
    \end{subfigure}\hfill%
    \begin{subfigure}[t]{0.31\linewidth}
        \vspace{0pt}
        \centering
        \includegraphics[width=\linewidth]{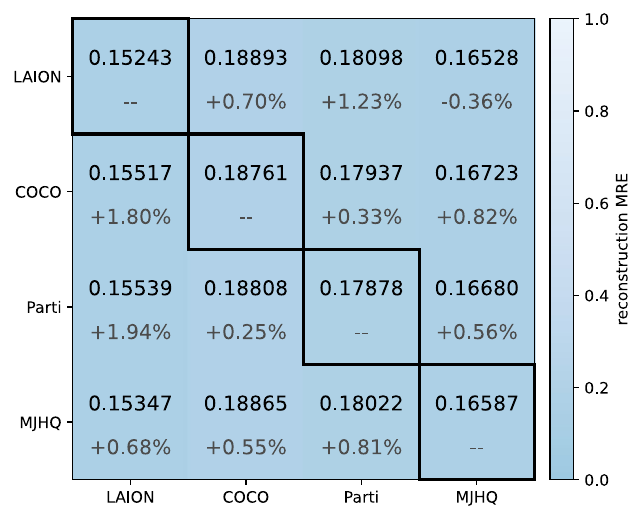}
        \caption{Cross-domain reconstruction error.}
    \end{subfigure}\hfill%
    \begin{subfigure}[t]{0.344\linewidth}
        \vspace{0pt}
        \centering
        \includegraphics[width=\linewidth]{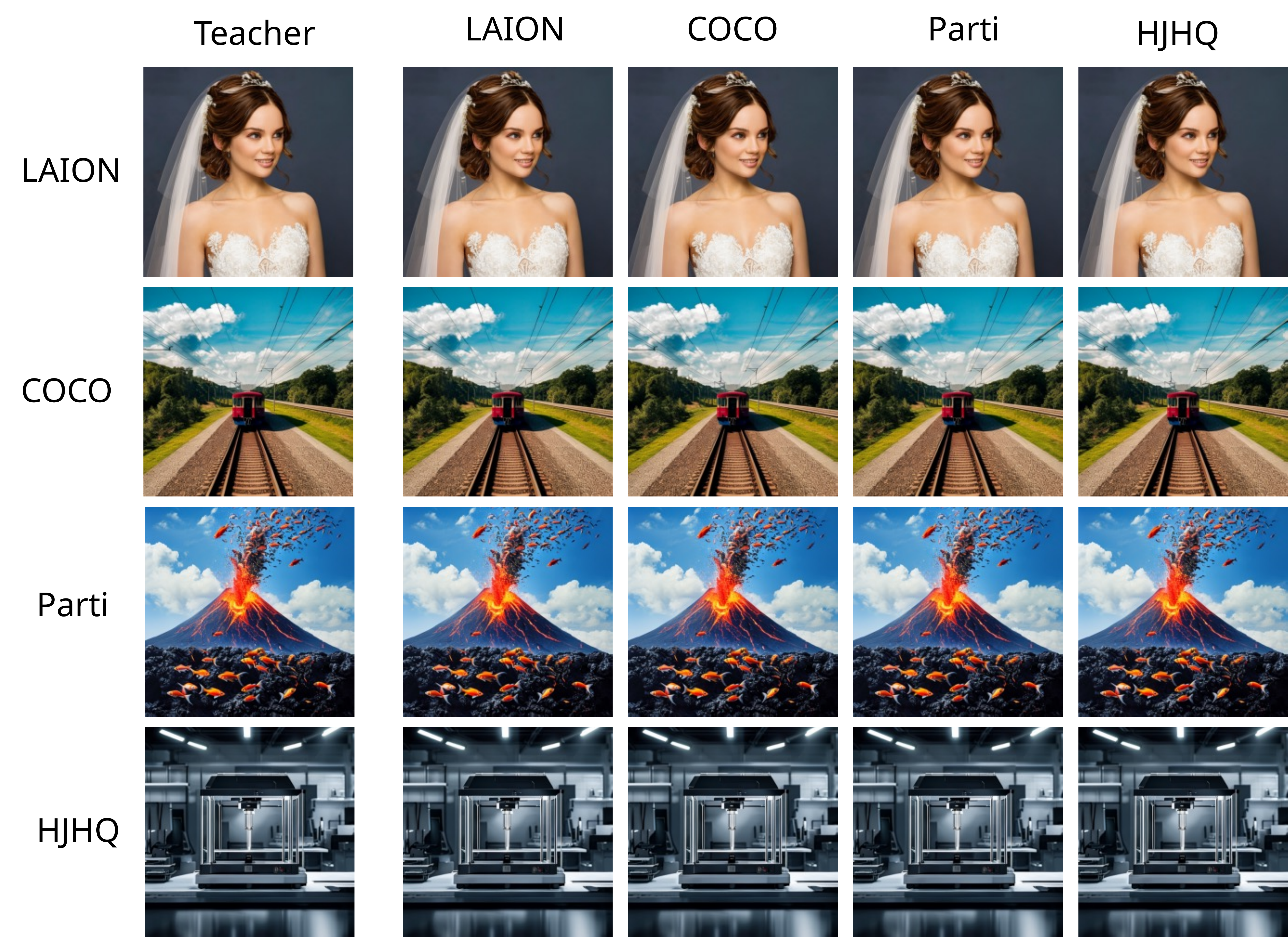}
        \caption{Cross-domain reconstruction examples.}
    \end{subfigure}
    \caption{Temporal basis overlap and cross-domain oracle reconstruction. (a) Pairwise overlap between temporal subspaces fitted on different prompt domains is measured by the cosine of two bases; the higher value indicates the impacter overlap. (b) Each column evaluates one domain using bases fitted on the domains listed by row, measured by reconstruction MRE. The annotations show relative changes from the diagonal error of the diagonal one, which presents the in-domain reconstruction MRE. (c) The images reconstructed from the same teacher trajectory look nearly identical across temporal bases fitted on different prompt domains.}
    \label{fig:domain}
\end{figure*}

\paragraph{Transfer across text domains.}
We further evaluate whether the global temporal basis sharing across prompts from different datasets. To verify it, we compare their weighted principal angles and exchange independently fitted bases across domains. In the basis-swap evaluation, each basis remains frozen, and coefficients are recomputed by full-trajectory projection on the evaluation domain. \Cref{fig:domain} shows that exchanging bases changes reconstruction errors only modestly relative to using a basis fitted in the evaluation domain. This supports transfer of the shared representation across the tested prompt domains; it does not establish generalization to arbitrary prompts or teachers.

\subsection{Comparison Study}
\label{sec:comparison}

We compare BasisFlow with seven distillation baselines at a matched
budget of four network evaluations, using the 50-NFE SANA-1.6B teacher
as the reference for teacher-alignment metrics. In
\cref{tab:comparison_sana_teacher_alignment}, BasisFlow and $\pi$-Flow
share the best mean metric rank on both LAION-Aesthetic (1.50) and
COCO 2014 (1.80).

\paragraph{LAION-Aesthetic.}
BasisFlow achieves the lowest KID-T ($0.740$ vs.\ $0.966$) and
CMMD-T ($0.0135$ vs.\ $0.0228$), reductions of $23.4\%$ and $40.8\%$
relative to $\pi$-Flow, respectively. The lower scores indicate that
BasisFlow's generated-image distribution more closely matches the
teacher's in both Inception and CLIP image feature
spaces~\cite{binkowski2018demystifying,jayasumana2024rethinking}.

\paragraph{COCO 2014.}
BasisFlow achieves the lowest FID ($18.60$ vs.\ $19.58$ for
$\pi$-Flow), which indicates closer agreement with
the distribution of real COCO images in Inception feature space.
It also achieves a lower KID-T than $\pi$-Flow ($0.451$ vs.\ $0.464$).
$\pi$-Flow leads on FID-T and LPIPS-T on both datasets and on
CMMD-T on COCO 2014.

\paragraph{Inference efficiency.}
Due to the fact that for each evaluation, the Basisflow predicts the initial velocity and trajectory coefficients. With precomputed cumulative basis values, a single analytic update gives the latent at the next sampling time
(\cref{fig:forward-process}). The final latent is decoded into an image.
$\pi$-Flow~\cite{chen2026pi} advances the latent by numerically
integrating its predicted velocity policy over successive substeps.
At four NFEs, BasisFlow records the lowest reported inference time in
\cref{tab:comparison_sana_teacher_alignment}, $460$\,ms versus
$547$\,ms for $\pi$-Flow, a $15.9\%$ reduction.

\begin{table*}[t]
    \centering
    \caption{Quality and teacher alignment of 4-NFE SANA-1.6B students.
    Metrics ending in \textnormal{-T} use teacher outputs as the reference.
    LPIPS-T pairs outputs by prompt and initial noise. COCO FID uses real
    images. KID-T is scaled by $10^3$. Rank is the mean metric rank per
    dataset. We use re-evaluated baseline scores where available.
    Bold marks the best value in each column.}
    \label{tab:comparison_sana_teacher_alignment}
    \scriptsize
    \setlength{\tabcolsep}{2pt}
    \renewcommand{\arraystretch}{1.0}
    \definecolor{meanrankgreen}{RGB}{0,102,51}
    \begin{tabular*}{0.96\textwidth}{@{\extracolsep{\fill}}l*{13}{c}@{}}
        \toprule
        Method & NFE $\downarrow$ & \shortstack{Speed\\(ms)}
        & \multicolumn{5}{c}{LAION-Aesthetic Held-out 5K}
        & \multicolumn{6}{c}{COCO 2014 (30K)} \\
        \cmidrule(lr){4-8}\cmidrule(lr){9-14}
        & & & FID-T $\downarrow$ & KID-T $\downarrow$ & CMMD-T $\downarrow$
          & LPIPS-T $\downarrow$ & \textcolor{meanrankgreen}{Rank $\downarrow$}
          & FID-T $\downarrow$ & FID $\downarrow$ & KID-T $\downarrow$
          & CMMD-T $\downarrow$ & LPIPS-T $\downarrow$
          & \textcolor{meanrankgreen}{Rank $\downarrow$} \\
        \midrule
        SDXL-Lightning~\cite{lin2024sdxl} & 4 & 475
        & 25.39 & 7.396 & 0.1682 & 0.563 & \textcolor{meanrankgreen}{7.00}
        & 13.58 & 20.00 & 4.436 & 0.1536 & 0.566
        & \textcolor{meanrankgreen}{5.40} \\
        LADD~\cite{sauer2024fast} & 4 & 471
        & 21.37 & 3.928 & 0.1266 & 0.667 & \textcolor{meanrankgreen}{6.50}
        & 9.00 & 23.41 & 1.909 & 0.0574 & 0.656
        & \textcolor{meanrankgreen}{6.00} \\
        AYF (FastGen)~\cite{sabour2506align} & 4 & 473
        & 14.87 & 1.950 & 0.0538 & 0.475 & \textcolor{meanrankgreen}{4.00}
        & 15.36 & 19.03 & 5.435 & 0.1388 & 0.498
        & \textcolor{meanrankgreen}{5.00} \\
        MFD~\cite{zhao2026mean} & 4 & 464
        & 23.19 & 6.205 & 0.2206 & 0.528 & \textcolor{meanrankgreen}{6.50}
        & 23.46 & 24.88 & 10.571 & 0.4615 & 0.577
        & \textcolor{meanrankgreen}{7.40} \\
        SenseFlow~\cite{ge2026senseflow} & 4 & 474
        & 14.88 & 2.376 & 0.0413 & 0.643 & \textcolor{meanrankgreen}{5.00}
        & 6.11 & 20.61 & 1.151 & 0.0509 & 0.643
        & \textcolor{meanrankgreen}{4.80} \\
        DMD2~\cite{yin2024improved} & 4 & 473
        & 12.96 & 1.164 & 0.0323 & 0.647 & \textcolor{meanrankgreen}{4.00}
        & 4.16 & 21.19 & \textbf{0.444} & 0.0193 & 0.641
        & \textcolor{meanrankgreen}{3.80} \\
        $\pi$-Flow~\cite{chen2026pi} & 4 & 547
        & \textbf{10.91} & 0.966 & 0.0228 & \textbf{0.380}
        & \textcolor{meanrankgreen}{\textbf{1.50}}
        & \textbf{3.18} & 19.58 & 0.464 & \textbf{0.0165}
        & \textbf{0.415} & \textcolor{meanrankgreen}{\textbf{1.80}} \\
        \midrule
        \textbf{BasisFlow (ours)} & 4 & \textbf{460}
        & 11.27 & \textbf{0.740} & \textbf{0.0135} & 0.402
        & \textcolor{meanrankgreen}{\textbf{1.50}}
        & 4.05 & \textbf{18.60} & 0.451 & 0.0181 & 0.437
        & \textcolor{meanrankgreen}{\textbf{1.80}} \\
        \bottomrule
    \end{tabular*}
\end{table*}

\subsection{Abalation Study}
\label{sec:abalation}

\paragraph{Importance of Multi-equation interval loss and GAN loss.}
We evaluate the contributions of the multi-interval equation loss $\mathcal L_{\mathrm{multi}}$ and GAN loss $\mathcal L_{\mathrm{g}}$ using three training settings: (A) GAN loss only, (B) multi-interval equation loss only, and (C) both losses. As shown in \cref{tab:loss-ablation}, these settings yield FID-T scores of $205.81$, $49.16$, and $4.05$, respectively. The combined objective therefore achieves substantially better distributional alignment with the teacher than either loss alone. 

\begin{table}[t]
    \centering
    \caption{Ablation of the multi-equation interval loss and GAN loss using 30K prompts from COCO 2014. Checkmarks indicate the losses enabled. FID-T ($\downarrow$) measures the distributional alignment between teacher and student outputs.}
    \label{tab:loss-ablation}
    \small
    \begin{tabular*}{\columnwidth}{@{\extracolsep{\fill}}ccr@{}}
        \toprule
        $\mathcal L_{\mathrm{multi}}$
                & $\mathcal L_{\mathrm{g}}$
                & FID-T $\downarrow$ \\
        \midrule
        -- & $\checkmark$ & 205.81 \\
        $\checkmark$ & -- & 49.16 \\
        $\checkmark$ & $\checkmark$ & \textbf{4.05} \\
        \bottomrule
    \end{tabular*}
\end{table}

\begin{figure}[t]
    \centering
    \captionsetup[subfigure]{font=footnotesize,justification=centering}
    \begin{subfigure}[t]{0.40\linewidth}
        \centering
        \includegraphics[width=\linewidth]{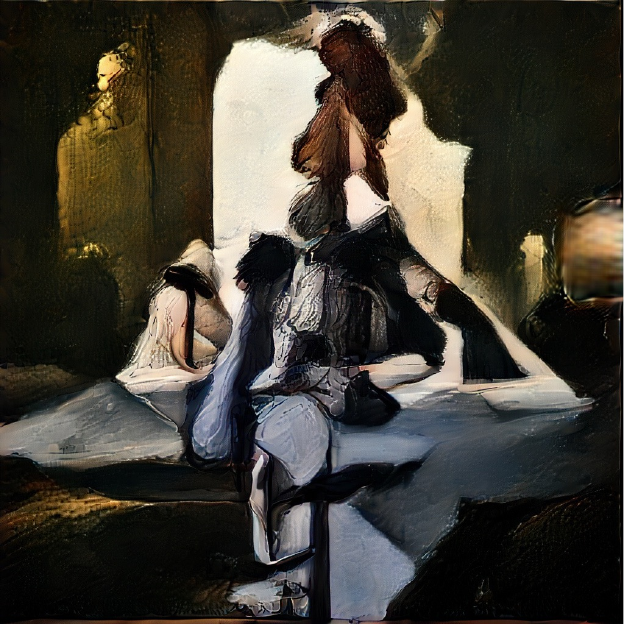}
        \caption{$\mathcal L_{\mathrm{g}}$}
        \label{fig:loss-gan-only}
    \end{subfigure}\hspace{0.02\linewidth}%
    \begin{subfigure}[t]{0.40\linewidth}
        \centering
        \includegraphics[width=\linewidth]{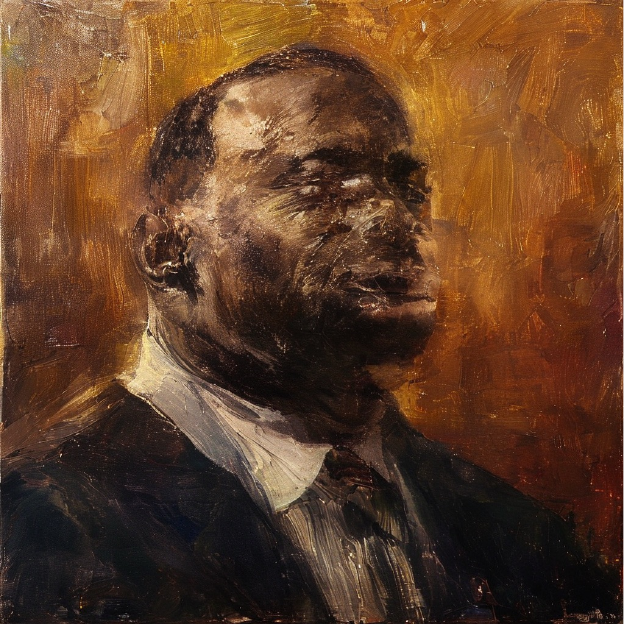}
        \caption{$\mathcal L_{\mathrm{multi}}$}
        \label{fig:loss-multi-only}
    \end{subfigure}
    \par\vspace{2pt}
    \begin{subfigure}[t]{0.40\linewidth}
        \centering
        \includegraphics[width=\linewidth]{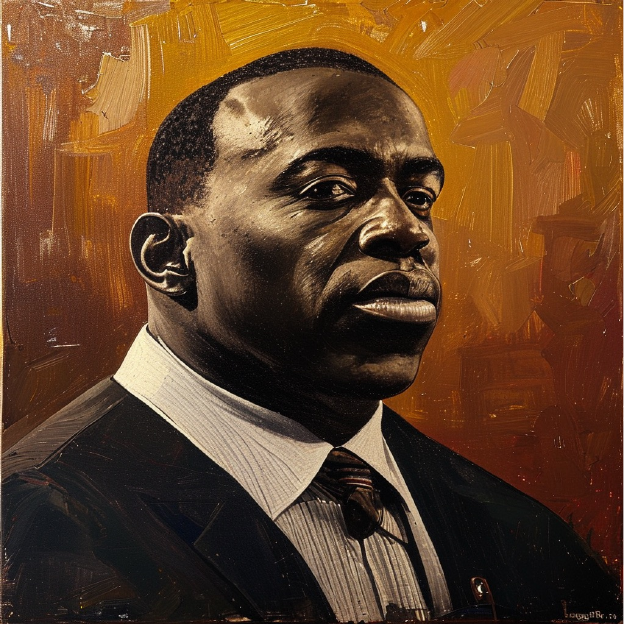}
        \caption{$\mathcal L_{\mathrm{multi}} + \mathcal L_{\mathrm{g}}$}
        \label{fig:loss-both}
    \end{subfigure}\hspace{0.02\linewidth}%
    \begin{subfigure}[t]{0.40\linewidth}
        \centering
        \includegraphics[width=\linewidth]{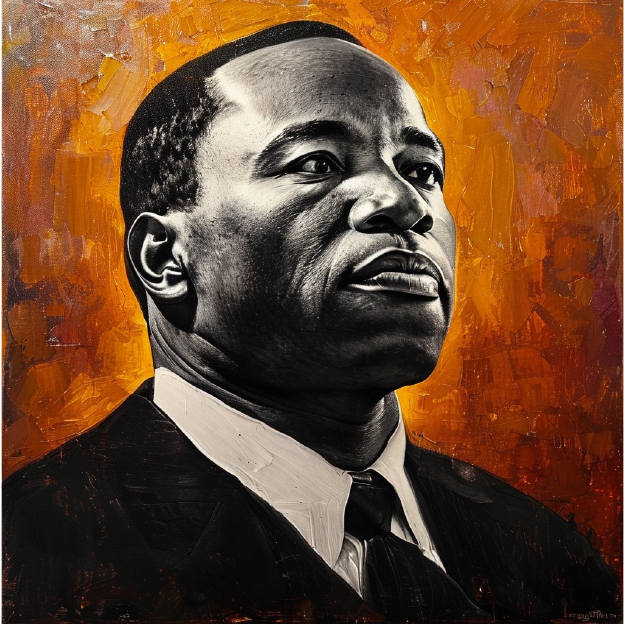}
        \caption{teacher}
        \label{fig:loss-teacher}
    \end{subfigure}
    \caption{Qualitative comparison of student outputs trained with different loss configurations. (a) Training with the GAN loss alone is prone to collapse. (b) With the multi-interval equation loss alone, the student struggles to predict trajectory parameters accurately enough for faithful reconstruction. (c) Combining $\mathcal L_{\mathrm{multi}}$ and $\mathcal L_{\mathrm{g}}$ improves image quality: $\mathcal L_{\mathrm{multi}}$ guides coarse trajectory reconstruction, while $\mathcal L_{\mathrm{g}}$ provides perceptual refinement.}
    \label{fig:loss-ablation-qualitative}
\end{figure}

\Cref{fig:loss-ablation-qualitative} illustrates the differences in reconstruction quality. The GAN-only experiment produces a collapsed outcome image compared to the teacher, showing the instability of GAN loss. Similarly, using only $\mathcal L_{\mathrm{multi}}$ recovers the coarse image structure but leaves noticeable errors in appearance and detail, suggesting that the student has not attained the parameter accuracy required for faithful reconstruction. However, joint training produces an image closer to the teacher, supporting the complementary roles of the two losses: $\mathcal L_{\mathrm{multi}}$ guides trajectory reconstruction, while $\mathcal L_{\mathrm{g}}$ provides perceptual refinement.

\paragraph{Number of Supervisions of Multi-interval Equation Loss.}
To test the effect of model performance under different numbers of supervisions $j$ contained in the multi-interval equation loss, we vary the number of intervals in the multi-interval equation loss and evaluate the distilled student using FID-T on COCO 2014. Let E1 be the teacher’s instantaneous velocity at the initial noise state. E2–E5 is mean velocities over increasingly long intervals that share the same starting time, with E5 spanning the full trajectory. Starting from all five intervals, we cumulatively remove E1 through E4 while keeping the endpoint and adversarial losses. As shown in \cref{tab:ablation-supervision-coco-fidt}, removing E1 lowers FID-T from 4.31 to 4.05. Removing E2 as well yields a similar score of 4.11, while further removing E3 and E4 raises FID-T to 5.08 and 6.06, respectively. Because the loss averages over the retained constraints, removing E1 shifts weight toward the four interval targets, which directly supervise latent displacements which help explain the initial improvement. However, more removals leave fewer constraints on intermediate latent states, which is insufficient to supervise multiple coefficients produced by student.

\begin{table}[t]
    \centering
    \caption{Outcome of Cumulative removal of number of supervised intervals $j$ of $\mathcal L_{\mathrm{multi}}$ on COCO 2014. 
    E1 is the velocity at the beginning of the trajectory. And E5 is the mean velocity of the whole trajectory.}
    \label{tab:ablation-supervision-coco-fidt}
    \begin{tabular}{lc}
        \toprule
        Supervision Intervals & FID-T $\downarrow$ \\
        \midrule
        E1--E5 & 4.31 \\
        E2--E5 & \textbf{4.05} \\
        E3--E5 & 4.11 \\
        E4--E5 & 5.08 \\
        E5 & 6.06 \\
        \bottomrule
    \end{tabular}
\end{table}

\paragraph{Number of Rank K.}
We vary the number of temporal coefficient vectors (K). As shown in \cref{tab:ablation-temporal-modes-coco-fidt}, COCO FID-T varies non-monotonically with (K), but the overall spread is modest (4.01–4.31) due to the highest eigenvalue ratio of the first basis shown in \cref{fig:basis-a}. Predicting fewer coefficients may make it easier for the student to learn the dominant temporal basis. But we use (K=4) due to more accurate oracle trajectory reconstruction.

\begin{table}[t]
    \centering
    \caption{Effect of the number of temporal basis functions on COCO 2014. 
    The $K=4$ reference reuses the E2--E5 model from
    \cref{tab:ablation-supervision-coco-fidt}.}
    \label{tab:ablation-temporal-modes-coco-fidt}
    \begin{tabular}{@{}lcccc@{}}
        \toprule
        Basis dimension $K$ & 1 & 2 & 3 & 4 \\
        \midrule
        FID-T $\downarrow$ & \textbf{4.01} & 4.31 & 4.15 & 4.05 \\
        \bottomrule
    \end{tabular}
\end{table}
\section{Discussion and Conclusion}
\label{sec:conclusion}

We introduced BasisFlow, a distillation framework that exploits the global low-rank temporal structure of the velocity field and reparameterizes each trajectory as a linear combination of shared global temporal basis functions, weighted by a small set of trajectory-specific parameters. Then we utilize it to train a student to predict the initial velocity and trajectory coefficients using multi-interval velocity supervision and an adversarial loss. The student integrates this representation analytically and refines its estimates at successive sampling steps. The experiment on the student from SANA-1.6B achieves comparable best performance with the SOTA method, with faster inference speed. However, to further improve the performance of BasisFlow, we need to explore alternative ways to measure velocity errors in the multi-interval equation loss.
\section{LLM Usage Statement}
\label{sec:llm}

The authors used Anthropic Claude and OpenAI Codex to implement research code according to the authors’ plans. OpenAI Codex assisted in developing and drafting detailed proofs for the theoretical results, following the authors’ proof outlines. It also assisted in revising the initial manuscript and producing figures and tables according to the authors’ specifications for their design and layout. The authors take responsibility for the final manuscript and its scientific claims.
{
    \small
    \bibliographystyle{ieeenat_fullname}
    \bibliography{main}

@String(CVPR= {IEEE Conf. Comput. Vis. Pattern Recog.})

@String(ICCV= {Int. Conf. Comput. Vis.})

@String(AAAI = {AAAI})

@String(CVPR  = {CVPR})

@String(ICCV  = {ICCV})

@article{ho2020denoising,
  title={Denoising diffusion probabilistic models},
  author={Ho, Jonathan and Jain, Ajay and Abbeel, Pieter},
  journal={Advances in neural information processing systems},
  volume={33},
  pages={6840--6851},
  year={2020}
}

@article{song2020score,
  title={Score-based generative modeling through stochastic differential equations},
  author={Song, Yang and Sohl-Dickstein, Jascha and Kingma, Diederik P and Kumar, Abhishek and Ermon, Stefano and Poole, Ben},
  journal={arXiv preprint arXiv:2011.13456},
  year={2020}
}

@article{lipman2022flow,
  title={Flow matching for generative modeling},
  author={Lipman, Yaron and Chen, Ricky TQ and Ben-Hamu, Heli and Nickel, Maximilian and Le, Matt},
  journal={arXiv preprint arXiv:2210.02747},
  year={2022}
}

@article{ho2022classifier,
  title={Classifier-free diffusion guidance},
  author={Ho, Jonathan and Salimans, Tim},
  journal={arXiv preprint arXiv:2207.12598},
  year={2022}
}

@article{zheng2023dpm,
  title={Dpm-solver-v3: Improved diffusion ode solver with empirical model statistics},
  author={Zheng, Kaiwen and Lu, Cheng and Chen, Jianfei and Zhu, Jun},
  journal={Advances in Neural Information Processing Systems},
  volume={36},
  pages={55502--55542},
  year={2023}
}

@inproceedings{shaul2024bespoke,
  title={Bespoke solvers for generative flow models},
  author={Shaul, Neta and Perez, Juan and Chen, Ricky TQ and Thabet, Ali and Pumarola, Albert and Lipman, Yaron},
  booktitle={International Conference on Learning Representations},
  volume={2024},
  pages={12510--12546},
  year={2024}
}

@article{pmlr-v235-shaul24a,
  title={Bespoke non-stationary solvers for fast sampling of diffusion and flow models (2024)},
  author={Shaul, Neta and Singer, Uriel and Chen, Ricky TQ and Le, Matthew and Thabet, Ali and Pumarola, Albert and Lipman, Yaron},
  journal={URL https://arxiv. org/abs/2403.01329},
  year={2024}
}

@article{zhao2024flowturbo,
  title={Flowturbo: Towards real-time flow-based image generation with velocity refiner},
  author={Zhao, Wenliang and Shi, Minglei and Yu, Xumin and Zhou, Jie and Lu, Jiwen},
  journal={Advances in Neural Information Processing Systems},
  volume={37},
  pages={4148--4176},
  year={2024}
}

@inproceedings{xie2025sana,
  title={SANA: Efficient high-resolution text-to-image synthesis with linear diffusion transformers},
  author={Xie, Enze and Chen, Junsong and Chen, Junyu and Cai, Han and Tang, Haotian and Lin, Yujun and Zhang, Zhekai and Li, Muyang and Zhu, Ligeng and Lu, Yao and others},
  booktitle={The Thirteenth International Conference on Learning Representations},
  year={2025}
}

@article{wang2025differentiable,
  title={Differentiable solver search for fast diffusion sampling},
  author={Wang, Shuai and Li, Zexian and Song, Tianhui and Li, Xubin and Ge, Tiezheng and Zheng, Bo and Wang, Limin and others},
  journal={arXiv preprint arXiv:2505.21114},
  year={2025}
}

@inproceedings{tan2026stork,
  title={Stork: Faster diffusion and flow matching sampling by resolving both stiffness and structure-dependence},
  author={Tan, Zheng and Wang, Weizhen and Bertozzi, Andrea and Ryu, Ernest},
  booktitle={International Conference on Learning Representations},
  volume={2026},
  pages={75478--75506},
  year={2026}
}

@inproceedings{ma2024deepcache,
  title={Deepcache: Accelerating diffusion models for free},
  author={Ma, Xinyin and Fang, Gongfan and Wang, Xinchao},
  booktitle={2024 IEEE/CVF Conference on Computer Vision and Pattern Recognition (CVPR)},
  pages={15762--15772},
  year={2024},
  organization={IEEE}
}

@inproceedings{liu2025timestep,
  title={Timestep embedding tells: It’s time to cache for video diffusion model},
  author={Liu, Feng and Zhang, Shiwei and Wang, Xiaofeng and Wei, Yujie and Qiu, Haonan and Zhao, Yuzhong and Zhang, Yingya and Ye, Qixiang and Wan, Fang},
  booktitle={2025 IEEE/CVF Conference on Computer Vision and Pattern Recognition (CVPR)},
  pages={7353--7363},
  year={2025},
  organization={IEEE}
}

@article{haghighi2026sencache,
  title={SenCache: Accelerating Diffusion Model Inference via Sensitivity-Aware Caching},
  author={Haghighi, Yasaman and Alahi, Alexandre},
  journal={arXiv preprint arXiv:2602.24208},
  year={2026}
}

@article{salimans2022progressive,
  title={Progressive distillation for fast sampling of diffusion models},
  author={Salimans, Tim and Ho, Jonathan},
  journal={arXiv preprint arXiv:2202.00512},
  year={2022}
}

@inproceedings{liu2023rectifiedflow,
  title     = {Flow Straight and Fast: Learning to Generate and
               Transfer Data with Rectified Flow},
  author    = {Liu, Xingchao and Gong, Chengyue and Liu, Qiang},
  booktitle = {International Conference on Learning Representations},
  year      = {2023},
  url       = {https://openreview.net/forum?id=XVjTT1nw5z}
}

@inproceedings{liu2023instaflow,
  title={Instaflow: One step is enough for high-quality diffusion-based text-to-image generation},
  author={Liu, Xingchao and Zhang, Xiwen and Ma, Jianzhu and Peng, Jian and others},
  booktitle={The twelfth international conference on learning representations},
  year={2023}
}

@article{song2023consistency,
  title={Consistency models},
  author={Song, Yang and Dhariwal, Prafulla and Chen, Mark and Sutskever, Ilya},
  journal={arXiv preprint arXiv:2303.01469},
  year={2023}
}

@article{luo2023latent,
  title={Latent consistency models: Synthesizing high-resolution images with few-step inference},
  author={Luo, Simian and Tan, Yiqin and Huang, Longbo and Li, Jian and Zhao, Hang},
  journal={arXiv preprint arXiv:2310.04378},
  year={2023}
}

@inproceedings{kim2024consistency,
  title={Consistency trajectory models: Learning probability flow ode trajectory of diffusion},
  author={Kim, Dongjun and Lai, Chieh-Hsin and Liao, WeiHsiang and Murata, Naoki and Takida, Yuhta and Uesaka, Toshimitsu and He, Yutong and Mitsufuji, Yuki and Ermon, Stefano},
  booktitle={International Conference on Learning Representations},
  volume={2024},
  pages={44493--44525},
  year={2024}
}

@article{wang2024phased,
  title={Phased consistency models},
  author={Wang, Fu-Yun and Huang, Zhaoyang and Bergman, Alexander W and Shen, Dazhong and Gao, Peng and Lingelbach, Michael and Sun, Keqiang and Bian, Weikang and Song, Guanglu and Liu, Yu and others},
  journal={Advances in neural information processing systems},
  volume={37},
  pages={83951--84009},
  year={2024}
}

@inproceedings{yin2024one,
  title={One-step diffusion with distribution matching distillation},
  author={Yin, Tianwei and Gharbi, Micha{\"e}l and Zhang, Richard and Shechtman, Eli and Durand, Fredo and Freeman, William T and Park, Taesung},
  booktitle={2024 IEEE/CVF Conference on Computer Vision and Pattern Recognition (CVPR)},
  pages={6613--6623},
  year={2024},
  organization={IEEE}
}

@article{yin2024improved,
  title={Improved distribution matching distillation for fast image synthesis},
  author={Yin, Tianwei and Gharbi, Micha{\"e}l and Park, Taesung and Zhang, Richard and Shechtman, Eli and Durand, Fredo and Freeman, William T},
  journal={Advances in neural information processing systems},
  volume={37},
  pages={47455--47487},
  year={2024}
}

@inproceedings{sauer2024adversarial,
  title={Adversarial diffusion distillation},
  author={Sauer, Axel and Lorenz, Dominik and Blattmann, Andreas and Rombach, Robin},
  booktitle={European Conference on Computer Vision},
  pages={87--103},
  year={2024},
  organization={Springer}
}

@inproceedings{sauer2024fast,
  title={Fast high-resolution image synthesis with latent adversarial diffusion distillation},
  author={Sauer, Axel and Boesel, Frederic and Dockhorn, Tim and Blattmann, Andreas and Esser, Patrick and Rombach, Robin},
  booktitle={SIGGRAPH Asia 2024 Conference Papers},
  pages={1--11},
  year={2024}
}

@article{lin2024sdxl,
  title={Sdxl-lightning: Progressive adversarial diffusion distillation},
  author={Lin, Shanchuan and Wang, Anran and Yang, Xiao},
  journal={arXiv preprint arXiv:2402.13929},
  year={2024}
}

@inproceedings{dao2025self,
  title={Self-corrected flow distillation for consistent one-step and few-step image generation},
  author={Dao, Quan and Phung, Hao and Dao, Trung Tuan and Metaxas, Dimitris N and Tran, Anh},
  booktitle={Proceedings of the AAAI Conference on Artificial Intelligence},
  volume={39},
  number={3},
  pages={2654--2662},
  year={2025}
}

@article{lu2410simplifying,
  title={Simplifying, stabilizing and scaling continuous-time consistency models, 2025},
  author={Lu, Cheng and Song, Yang},
  journal={URL https://arxiv. org/abs/2410.11081},
  year={2025}
}

@article{sabour2506align,
  title={Align your flow: Scaling continuous-time flow map distillation, 2025},
  author={Sabour, Amirmojtaba and Fidler, Sanja and Kreis, Karsten},
  journal={URL https://arxiv. org/abs/2506.14603},
  year={2025}
}

@inproceedings{luo2025you,
  title={You only sample once: Taming one-step text-to-image synthesis by self-cooperative diffusion gans},
  author={Luo, Yihong and Chen, Xiaolong and Qu, Xinghua and Hu, Tianyang and Tang, Jing},
  booktitle={International Conference on Learning Representations},
  volume={2025},
  pages={89196--89217},
  year={2025}
}

@inproceedings{lu2025adversarial,
  title={Adversarial distribution matching for diffusion distillation towards efficient image and video synthesis},
  author={Lu, Yanzuo and Ren, Yuxi and Xia, Xin and Lin, Shanchuan and Wang, Xing and Xiao, Xuefeng and Ma, Andy J and Xie, Xiaohua and Lai, Jian-Huang},
  booktitle={2025 IEEE/CVF International Conference on Computer Vision (ICCV)},
  pages={16818--16829},
  year={2025},
  organization={IEEE}
}

@article{luo2503learning,
  title={Learning few-step diffusion models by trajectory distribution matching (2025)},
  author={Luo, Yihong and Hu, Tianyang and Sun, Jiacheng and Cai, Yujun and Tang, Jing},
  journal={arXiv preprint arXiv:2503.06674},
  year=2025
}

@inproceedings{chen2025sana,
  title={Sana-sprint: One-step diffusion with continuous-time consistency distillation},
  author={Chen, Junsong and Xue, Shuchen and Zhao, Yuyang and Yu, Jincheng and Paul, Sayak and Chen, Junyu and Cai, Han and Han, Song and Xie, Enze},
  booktitle={2025 IEEE/CVF International Conference on Computer Vision (ICCV)},
  pages={16185--16195},
  year={2025},
  organization={IEEE}
}

@inproceedings{chadebec2025flash,
  title={Flash diffusion: Accelerating any conditional diffusion model for few steps image generation},
  author={Chadebec, Clement and Tasar, Onur and Benaroche, Eyal and Aubin, Benjamin},
  booktitle={Proceedings of the AAAI Conference on Artificial Intelligence},
  volume={39},
  number={15},
  pages={15686--15695},
  year={2025}
}

@inproceedings{ge2026senseflow,
    title={SenseFlow: Scaling Distribution Matching for Flow-based Text-to-Image Distillation},
    author={Xingtong Ge and Xin Zhang and Tongda Xu and Yi Zhang and Xinjie Zhang and Yan Wang and Jun Zhang},
    booktitle={The Fourteenth International Conference on Learning Representations},
    year={2026},
    url={https://openreview.net/forum?id=bhdvdYJ8WZ}
}

@misc{fan2025phased,
    title={Phased {DMD}: Few-step Distribution Matching Distillation via Score Matching within Subintervals},
    author={Xiangyu Fan and Zesong Qiu and Zhuguanyu Wu and Fanzhou Wang and Zhiqian Lin and Tianxiang Ren and Dahua Lin and Ruihao Gong and Lei Yang},
    year={2025},
    url={https://openreview.net/forum?id=zzJTo7ujql}
}

@inproceedings{gu2026anyflow,
  title={Anyflow: Any-step video diffusion model with on-policy flow map distillation},
  author={Gu, Yuchao and Fang, Guian and Jiang, Yuxin and Mao, Weijia and Han, Song and Cai, Han and Shou, Mike Zheng},
  booktitle={European Conference on Computer Vision},
  pages={163--181},
  year={2026},
  organization={Springer}
}

@inproceedings{zhou2024fast,
  title={Fast ode-based sampling for diffusion models in around 5 steps},
  author={Zhou, Zhenyu and Chen, Defang and Wang, Can and Chen, Chun},
  booktitle={2024 IEEE/CVF Conference on Computer Vision and Pattern Recognition (CVPR)},
  pages={7777--7786},
  year={2024},
  organization={IEEE}
}

@article{chen2024trajectory,
  title={On the trajectory regularity of ode-based diffusion sampling},
  author={Chen, Defang and Zhou, Zhenyu and Wang, Can and Shen, Chunhua and Lyu, Siwei},
  journal={arXiv preprint arXiv:2405.11326},
  year={2024}
}

@article{bai2026hierarchical,
  title={Hierarchical Koopman diffusion: Fast generation with interpretable diffusion trajectory},
  author={Bai, Hanru and Ding, Weiyang and Zou, Difan},
  journal={Advances in Neural Information Processing Systems},
  volume={38},
  pages={87345--87379},
  year={2026}
}

@article{berman2026one,
  title={One-step offline distillation of diffusion-based models via Koopman modeling},
  author={Berman, Nimrod and Naiman, Ilan and Eliasof, Moshe and Zisling, Hedi and Azencot, Omri},
  journal={Advances in Neural Information Processing Systems},
  volume={38},
  pages={14776--14811},
  year={2026}
}

@inproceedings{liu2025reusing,
  title={From reusing to forecasting: Accelerating diffusion models with taylorseers},
  author={Liu, Jiacheng and Zou, Chang and Lyu, Yuanhuiyi and Chen, Junjie and Zhang, Linfeng},
  booktitle={2025 IEEE/CVF International Conference on Computer Vision (ICCV)},
  pages={15853--15863},
  year={2025},
  organization={IEEE}
}

@article{cui2026tc,
  title={TC-Pad$\backslash$'e: Trajectory-Consistent Pad$\backslash$'e Approximation for Diffusion Acceleration},
  author={Cui, Benlei and He, Shaoxuan and Huang, Bukun and Ye, Zhizeng and Sun, Yunyun and Huang, Longtao and Xue, Hui and Yang, Yang and Tang, Jingqun and Zhao, Zhou and others},
  journal={arXiv preprint arXiv:2603.02943},
  year={2026}
}

@inproceedings{lin2014microsoft,
  title={Microsoft coco: Common objects in context},
  author={Lin, Tsung-Yi and Maire, Michael and Belongie, Serge and Hays, James and Perona, Pietro and Ramanan, Deva and Doll{\'a}r, Piotr and Zitnick, C Lawrence},
  booktitle={European conference on computer vision},
  pages={740--755},
  year={2014},
  organization={Springer}
}

@article{yu2022scaling,
  title={Scaling autoregressive models for content-rich text-to-image generation},
  author={Yu, Jiahui and Xu, Yuanzhong and Koh, Jing Yu and Luong, Thang and Baid, Gunjan and Wang, Zirui and Vasudevan, Vijay and Ku, Alexander and Yang, Yinfei and Ayan, Burcu Karagol and others},
  journal={arXiv preprint arXiv:2206.10789},
  volume={2},
  number={3},
  pages={5},
  year={2022}
}

@article{li2024playground,
  title={Playground v2. 5: Three insights towards enhancing aesthetic quality in text-to-image generation},
  author={Li, Daiqing and Kamko, Aleks and Akhgari, Ehsan and Sabet, Ali and Xu, Linmiao and Doshi, Suhail},
  journal={arXiv preprint arXiv:2402.17245},
  year={2024}
}

@inproceedings{chen2026pi,
  title={pi-flow: Policy-based few-step generation via imitation distillation},
  author={Chen, Hansheng and Zhang, Kai and Tan, Hao and Guibas, Leonidas and Wetzstein, Gordon and Bi, Sai},
  booktitle={International Conference on Learning Representations},
  volume={2026},
  pages={151521--151547},
  year={2026}
}

@article{zhao2026mean,
  title={Mean Flow Distillation: Robust and Stable Distillation for Flow Matching Models},
  author={Zhao, An and Zhang, Shengyuan and Sun, Zhongjian and Zhou, Yixiang and Li, Zejian and Yang, Ling and Chen, Tianrun and Sun, Lingyun},
  journal={arXiv preprint arXiv:2606.11155},
  year={2026}
}

@article{heusel2017gans,
  title={Gans trained by a two time-scale update rule converge to a local nash equilibrium},
  author={Heusel, Martin and Ramsauer, Hubert and Unterthiner, Thomas and Nessler, Bernhard and Hochreiter, Sepp},
  journal={Advances in neural information processing systems},
  volume={30},
  year={2017}
}

@inproceedings{zhang2018unreasonable,
  title={The unreasonable effectiveness of deep features as a perceptual metric},
  author={Zhang, Richard and Isola, Phillip and Efros, Alexei A and Shechtman, Eli and Wang, Oliver},
  booktitle={2018 IEEE/CVF conference on computer vision and pattern recognition},
  pages={586--595},
  year={2018},
  organization={IEEE}
}

@article{binkowski2018demystifying,
  title={Demystifying mmd gans},
  author={Bi{\'n}kowski, Miko{\l}aj and Sutherland, Danica J and Arbel, Michael and Gretton, Arthur},
  journal={arXiv preprint arXiv:1801.01401},
  year={2018}
}

@article{schuhmann2022laion,
  title={Laion-5b: An open large-scale dataset for training next generation image-text models},
  author={Schuhmann, Christoph and Beaumont, Romain and Vencu, Richard and Gordon, Cade and Wightman, Ross and Cherti, Mehdi and Coombes, Theo and Katta, Aarush and Mullis, Clayton and Wortsman, Mitchell and others},
  journal={Advances in neural information processing systems},
  volume={35},
  pages={25278--25294},
  year={2022}
}

@article{kirstain2023pick,
  title={Pick-a-pic: An open dataset of user preferences for text-to-image generation},
  author={Kirstain, Yuval and Polyak, Adam and Singer, Uriel and Matiana, Shahbuland and Penna, Joe and Levy, Omer},
  journal={Advances in neural information processing systems},
  volume={36},
  pages={36652--36663},
  year={2023}
}

@article{wu2023human,
  title={Human preference score v2: A solid benchmark for evaluating human preferences of text-to-image synthesis},
  author={Wu, Xiaoshi and Hao, Yiming and Sun, Keqiang and Chen, Yixiong and Zhu, Feng and Zhao, Rui and Li, Hongsheng},
  journal={arXiv preprint arXiv:2306.09341},
  year={2023}
}

@inproceedings{xu2023imagereward,
  title     = {{ImageReward}: Learning and Evaluating Human
               Preferences for Text-to-Image Generation},
  author    = {Xu, Jiazheng and Liu, Xiao and Wu, Yuchen and
               Tong, Yuxuan and Li, Qinkai and Ding, Ming and
               Tang, Jie and Dong, Yuxiao},
  booktitle = {Advances in Neural Information Processing Systems},
  volume    = {36},
  pages     = {15903--15935},
  year      = {2023}
}

@inproceedings{lin2024evaluating,
  title={Evaluating text-to-visual generation with image-to-text generation},
  author={Lin, Zhiqiu and Pathak, Deepak and Li, Baiqi and Li, Jiayao and Xia, Xide and Neubig, Graham and Zhang, Pengchuan and Ramanan, Deva},
  booktitle={European Conference on Computer Vision},
  pages={366--384},
  year={2024},
  organization={Springer}
}

@inproceedings{jayasumana2024rethinking,
  title={Rethinking fid: Towards a better evaluation metric for image generation},
  author={Jayasumana, Sadeep and Ramalingam, Srikumar and Veit, Andreas and Glasner, Daniel and Chakrabarti, Ayan and Kumar, Sanjiv},
  booktitle={2024 IEEE/CVF Conference on Computer Vision and Pattern Recognition (CVPR)},
  pages={9307--9315},
  year={2024},
  organization={IEEE}
}

@article{wang2025unified,
  title={Unified reward model for multimodal understanding and generation},
  author={Wang, Yibin and Zang, Yuhang and Li, Hao and Jin, Cheng and Wang, Jiaqi},
  journal={arXiv preprint arXiv:2503.05236},
  year={2025}
}

@article{fu2026terravis,
  title={TerraVis: Towards Evaluation of World-Grounded Visual Consistency in Text-to-Image Generation via MLLM Workflows},
  author={Fu, Shuai and Gu, Jing and Zhou, Jian and Duan, Zicheng and Zhou, Gengze and Wu, Qi},
  journal={arXiv preprint arXiv:2610.02959},
  year={2026}
}

@inproceedings{radford2021learning,
  title={Learning transferable visual models from natural language supervision},
  author={Radford, Alec and Kim, Jong Wook and Hallacy, Chris and Ramesh, Aditya and Goh, Gabriel and Agarwal, Sandhini and Sastry, Girish and Askell, Amanda and Mishkin, Pamela and Clark, Jack and others},
  booktitle={International conference on machine learning},
  pages={8748--8763},
  year={2021},
  organization={PmLR}
}

@article{gatmiry2026high,
  title={High-accuracy and dimension-free sampling with diffusions},
  author={Gatmiry, Khashayar and Chen, Sitan and Salim, Adil},
  journal={arXiv preprint arXiv:2601.10708},
  year={2026}
}
}

\clearpage
\setcounter{page}{1}
\maketitlesupplementary

\section{Derivation of the Temporal Basis}
\label{app:temporal-basis}

This section derives the shared temporal basis used in our method while retaining sample-specific coefficient vectors.
We define the sampled residual trajectories in \cref{app:definition}, introduce their shared low-rank representation in \cref{app:basis-decomposition}, formulate the weighted objective in \cref{app:objective}, and derive the optimal basis and coefficients in \cref{app:solve}.


\subsection{Problem Definition}
\label{app:definition}
Assume we sample the pretrained diffusion model at the unified discrete time grid:

\begin{equation}
    \label{eq:time-grid}
    0 = t_0 < t_1 <\cdots < t_T = 1,
\end{equation}

For each of $N$ teacher trajectories, we evaluate velocities at the $T$ Euler input times $t_0,\ldots,t_{T-1}$:

\begin{equation}
    \vv_{t_j}^i \in \R^{D}, \quad i=1,\dots,N,\quad j=0,\dots,T-1
    \label{eq:velocity-samples}
\end{equation}

Here $D$ is the latent dimension. We anchor each velocity trajectory by subtracting its initial velocity at $t_0$, giving the residual rows:

\begin{equation}
    \bm{\mathrm{R}}_{j,:}^i = (\vv_{t_j}^i - \vv_{t_0}^i)^{\top}, \qquad \bm{\mathrm{R}}^i \in \R^{T \times D}
    \label{eq:residual}
\end{equation}

We seek a shared temporal basis $\bm{\Phi}$ with entries $\bm{\Phi}_{jk} = \phi_{k,t_j}$ such that:

\begin{equation}
    \vv_{t_j}^i \approx \vv_{t_0}^i + \sum_{k=1}^{K} \va_{k}^i \phi_{k, t_j}, 
    \qquad \va_k^i \in \R^{D} 
    \label{eq:v-equation}
\end{equation}

with the anchoring constraint:

\begin{equation}
    \phi_{k, 0} = 0 
    \label{eq:phi-zero}
\end{equation}

\subsection{Velocity Dynamics under the Basis Decomposition}
\label{app:basis-decomposition}

We stack the residual rows to form $\bm{\mathrm{R}}^i$:

\begin{equation}
    \bm{\mathrm{R}}^{i} = \begin{bmatrix}
        \bm{\mathrm{R}}_{0,:}^i \\
        \bm{\mathrm{R}}_{1,:}^i \\
        \vdots \\
        \bm{\mathrm{R}}_{T-1,:}^i
    \end{bmatrix} \in \R^{T \times D}
    \label{eq:r}
\end{equation}

The rows of \cref{eq:r} describe the velocity residuals of trajectory $i$ over the sampled times. We make the following assumption:

\begin{assumption}[Low-rank Representation Approximation]
\label{ass:low-rank}
For every trajectory $i$, the residual matrix can be approximated using the same temporal basis $\bm{\Phi}\in\mathbb R^{T\times K}$ and a sample-specific coefficient matrix $\bm{\mathrm{A}}^i\in\mathbb R^{K\times D}$, whose rows satisfy $(\bm{\mathrm{A}}^i)_{k,:}=(\va_k^i)^\top$:

\begin{equation}
    \label{eq:A}
    \bm{\mathrm{R}}^{i} \approx \bm{\Phi}\bm{\mathrm{A}}^{i} \in \R^{T\times D},\qquad K \ll T
\end{equation}

\end{assumption}

According to Assumption \ref{ass:low-rank}, we project the residuals into the shared subspace spanned by the temporal basis:

\begin{equation}
    \operatorname{span}(\bm{\Phi}) \otimes \R^{D}
    \label{eq:span}
\end{equation}

\subsection{Learning the Weighted Low-rank Objective}
\label{app:objective}

Following the teacher schedule in \cref{eq:optimization-a}, let $\Delta t_j=t_{j+1}-t_j>0$. The normalized positive temporal weights and their diagonal matrix are:

\begin{equation}
    \begin{aligned}
    w_j &= \frac{\Delta t_j}{\sum_{\ell=0}^{T-1}\Delta t_\ell},\\
    \bm{\mathrm{W}} &= \operatorname{diag}(w_0,\ldots,w_{T-1})\succ0.
\end{aligned}
    \label{eq:weights}
\end{equation}

We then jointly learn a \(\bm{\mathrm{W}}\)-orthonormal basis \(\bm{\Phi}\) 
and the corresponding sample-specific coefficients \(\{\bm{\mathrm{A}}^i\}_{i=1}^N\) 
by solving the following weighted low-rank approximation problem:

\begin{equation}
    \begin{aligned}
        \min_{\bm{\Phi},\{\bm{\mathrm{A}}^i\}_{i=1}^{N}} \quad &
        \sum_{i=1}^{N} \left\|\bm{\mathrm{W}}^{1/2}\left(\bm{\mathrm{R}}^i-\bm{\Phi}\bm{\mathrm{A}}^i\right)\right\|_{\mathrm{F}}^{2} \\
        \text{s.t.}
        \quad & \bm{\Phi}^{\top}\bm{\mathrm{W}}\bm{\Phi}=\bm{\mathrm{I}}_{K}, \qquad \bm{\Phi}_{0,:}=\bm0^\top.
    \end{aligned}
\label{eq:optimization}
\end{equation}

\subsection{Solving the Weighted Low-rank Approximation Problem}
\label{app:solve}

We denote the weighted Frobenius norm as:

\begin{equation}
    \label{eq:norm}
    \|\bm{\mathrm{X}}\|_{\bm{\mathrm{W}},\mathrm{F}}^2 \coloneqq \|\bm{\mathrm{W}}^{1/2}\bm{\mathrm{X}}\|_{\mathrm{F}}^2.
\end{equation}

Fix any feasible temporal basis $\bm{\Phi}$ in \cref{eq:optimization}. The coefficient estimation then decouples across trajectories into the following weighted least-squares problems:

\begin{equation}
    \label{eq:argmin}
    (\bm{\mathrm{A}}^i)^{\star} = \argmin_{\bm{\mathrm{A}}} \|\bm{\mathrm{R}}^i-\bm{\Phi} \bm{\mathrm{A}}\|_{\bm{\mathrm{W}},\mathrm{F}}^2.
\end{equation}

The normal equations for \cref{eq:argmin} are:

\begin{equation}
    \label{eq:normal-equation}
    \bm{\Phi}^\top \bm{\mathrm{W}}\bm{\Phi} (\bm{\mathrm{A}}^i)^{\star}= \bm{\Phi}^\top \bm{\mathrm{W}} \bm{\mathrm{R}}^i.
\end{equation}

Then we get the closed-form solution of $(\bm{\mathrm{A}}^i)^{\star}$ as:

\begin{equation}
\label{eq:close-form}
\begin{aligned}
    (\bm{\mathrm{A}}^i)^{\star}
    &= (\bm{\Phi}^\top\bm{\mathrm{W}}\bm{\Phi})^{-1}\bm{\Phi}^\top\bm{\mathrm{W}}\bm{\mathrm{R}}^i \\
    &= \bm{\Phi}^\top\bm{\mathrm{W}}\bm{\mathrm{R}}^i.
\end{aligned}
\end{equation}

We define the aggregated temporal Gram matrix of the residuals as:

\begin{equation}
    \label{eq:gram-matrix}
    \bm{\mathrm{G}} \coloneqq \sum_{i=1}^{N}\bm{\mathrm{R}}^i(\bm{\mathrm{R}}^i)^{\top}  \qquad \bm{\mathrm{G}} \in \R^{T \times T}.
\end{equation}

For the optimization problem \cref{eq:optimization}, we can rewrite it as:

\begin{equation}
    \label{eq:optimization-rewrite}
    \mathcal{J}(\bm{\Phi}, \{\bm{\mathrm{A}}^i\}_{i=1}^{N}) = \sum_{i=1}^{N} \|\bm{\mathrm{R}}^i - \bm{\Phi} \bm{\mathrm{A}}^i \|_{\bm{\mathrm{W}},\mathrm{F}}^2
\end{equation}

For a single sample, we have:

\begin{equation}
\label{eq:single-sample-objective}
    \begin{aligned}
        \mathcal{J}^{i} 
        &= \operatorname{tr}\!\left[(\bm{\mathrm{R}}^{i}-\bm{\Phi}\bm{\mathrm{A}}^{i})^{\top}\bm{\mathrm{W}}(\bm{\mathrm{R}}^{i}-\bm{\Phi}\bm{\mathrm{A}}^{i})\right] \\
        &= \operatorname{tr}\!\left((\bm{\mathrm{R}}^{i})^{\top}\bm{\mathrm{W}}\bm{\mathrm{R}}^{i}\right) \\
        &\quad -2\operatorname{tr}\!\left((\bm{\mathrm{A}}^{i})^{\top}\bm{\Phi}^{\top}\bm{\mathrm{W}}\bm{\mathrm{R}}^{i}\right) \\
        &\quad+ \operatorname{tr}\!\left((\bm{\mathrm{A}}^{i})^{\top}\bm{\Phi}^{\top}\bm{\mathrm{W}}\bm{\Phi}\bm{\mathrm{A}}^{i}\right).
    \end{aligned}
\end{equation}

Substituting \cref{eq:close-form} into \cref{eq:single-sample-objective} gives:

\begin{equation}
\label{eq:single-sample-objective-I}
\begin{aligned}
    \mathcal{J}^{i}
    &= \operatorname{tr}\!\left((\bm{\mathrm{R}}^{i})^{\top}\bm{\mathrm{W}}\bm{\mathrm{R}}^{i}\right)
       \\
    &\quad -2\operatorname{tr}\!\left((\bm{\mathrm{A}}^{i})^{\top}(\bm{\mathrm{A}}^i)^{\star}\right) \\
    &\quad + \operatorname{tr}\!\left((\bm{\mathrm{A}}^{i})^{\top}\bm{\Phi}^{\top}\bm{\mathrm{W}}\bm{\Phi}\bm{\mathrm{A}}^{i}\right).
\end{aligned}
\end{equation}

Using $\bm{\Phi}^{\top}\bm{\mathrm{W}}\bm{\Phi}=\bm{\mathrm{I}}_K$, we obtain:

\begin{equation}
\label{eq:single-sample-objective-II}
\begin{aligned}
    \mathcal{J}^{i}
    &= \operatorname{tr}\!\left((\bm{\mathrm{R}}^{i})^{\top}\bm{\mathrm{W}}\bm{\mathrm{R}}^{i}\right)
       \\
    &\quad -2\operatorname{tr}\!\left((\bm{\mathrm{A}}^{i})^{\top}(\bm{\mathrm{A}}^i)^{\star}\right) \\
    &\quad + \operatorname{tr}\!\left((\bm{\mathrm{A}}^i)^{\top}\bm{\mathrm{A}}^i\right) \\
    &= \operatorname{tr}\!\left((\bm{\mathrm{R}}^{i})^{\top}\bm{\mathrm{W}}\bm{\mathrm{R}}^{i}\right)
       \\
    &\quad + \|\bm{\mathrm{A}}^{i}-(\bm{\mathrm{A}}^i)^{\star}\|_{\mathrm{F}}^2
       - \|(\bm{\mathrm{A}}^i)^{\star}\|_{\mathrm{F}}^2.
\end{aligned}
\end{equation}

The minimum of \cref{eq:single-sample-objective-II} is attained at $\bm{\mathrm{A}}^i=(\bm{\mathrm{A}}^i)^\star$, giving:

\begin{equation}
\label{eq:Jstar}
\begin{aligned}
\mathcal J_\star^i&\coloneqq\operatorname{tr}\!\left((\bm{\mathrm{R}}^i)^\top\bm{\mathrm{W}}\bm{\mathrm{R}}^i\right)\\
&\quad-\|(\bm{\mathrm{A}}^i)^\star\|_{\mathrm F}^2\\
&=\operatorname{tr}\!\left((\bm{\mathrm{R}}^i)^\top\bm{\mathrm{W}}\bm{\mathrm{R}}^i\right)\\
&\quad-\operatorname{tr}\!\left((\bm{\mathrm{A}}^i)^{\star\top}(\bm{\mathrm{A}}^i)^\star\right).
\end{aligned}
\end{equation}

Substituting \cref{eq:close-form} into \cref{eq:Jstar} gives:

\begin{equation}
\label{eq:Jstar-II}
\begin{aligned}
\mathcal J_\star^i&=\operatorname{tr}\!\left((\bm{\mathrm{R}}^i)^\top\bm{\mathrm{W}}\bm{\mathrm{R}}^i\right)\\
&\quad-\operatorname{tr}\!\left(\bm{\Phi}^\top\bm{\mathrm{W}}\bm{\mathrm{R}}^i(\bm{\mathrm{R}}^i)^\top\bm{\mathrm{W}}\bm{\Phi}\right).
\end{aligned}
\end{equation}

Next, considering all samples, we have:

\begin{equation}
\label{eq:Jstar-all}
\begin{aligned}
    \mathcal{J}_{\star}
    &= \sum_{i=1}^{N}\mathcal{J}_{\star}^{i} \\
    &= \sum_{i=1}^{N}\operatorname{tr}\!\left((\bm{\mathrm{R}}^{i})^{\top}\bm{\mathrm{W}}\bm{\mathrm{R}}^{i}\right) \\
    &\quad - \sum_{i=1}^{N}\operatorname{tr}\!\left(\bm{\Phi}^{\top}\bm{\mathrm{W}}\bm{\mathrm{R}}^i(\bm{\mathrm{R}}^i)^{\top}\bm{\mathrm{W}}\bm{\Phi}\right).
\end{aligned}
\end{equation}

Substituting \cref{eq:gram-matrix} into \cref{eq:Jstar-all} yields:

\begin{equation}
    \label{eq:Jstar-III}
    \mathcal{J}_{\star} = \operatorname{tr}\!\left(\bm{\mathrm{W}}\bm{\mathrm{G}}\right)- \operatorname{tr}\!\left(\bm{\Phi}^{\top}\bm{\mathrm{W}}\bm{\mathrm{G}}\bm{\mathrm{W}}\bm{\Phi}\right)
\end{equation}

Therefore, minimizing \cref{eq:optimization} is equivalent to the following trace maximization:

\begin{equation}
    \begin{aligned}
        \max_{\bm{\Phi}} \quad &
        \operatorname{tr}\left(\bm{\Phi}^\top \bm{\mathrm{W}}\bm{\mathrm{G}}\bm{\mathrm{W}}\bm{\Phi}\right) \\
        \text{s.t.}
        \quad & \bm{\Phi}^{\top}\bm{\mathrm{W}}\bm{\Phi}=\bm{\mathrm{I}}_{K}, \qquad \bm{\Phi}_{0,:}=\bm0^\top.
    \end{aligned}
\label{eq:energy-maximization}
\end{equation}

Let 
\begin{equation}
\label{eq:u-g}
\begin{aligned}
\bm{\mathrm{Q}}&=\bm{\mathrm{W}}^{1/2}\bm{\Phi},\\
\widetilde{\bm{\mathrm{G}}}&=\bm{\mathrm{W}}^{1/2}\bm{\mathrm{G}}\bm{\mathrm{W}}^{1/2}.
\end{aligned}
\end{equation}

With this change of variables, \cref{eq:energy-maximization} becomes:

\begin{equation}
    \begin{aligned}
        \max_{\bm{\mathrm{Q}}} \quad &
        \operatorname{tr}\left(\bm{\mathrm{Q}}^\top \widetilde{\bm{\mathrm{G}}}\bm{\mathrm{Q}}\right) \\
        \text{s.t.}
        \quad & \bm{\mathrm{Q}}^{\top}\bm{\mathrm{Q}}=\bm{\mathrm{I}}_{K}, \qquad \bm{\mathrm{Q}}_{0,:}=\bm0^\top.
    \end{aligned}
\label{eq:energy-maximization-II}
\end{equation}

Let $\widetilde{\bm{\mathrm{G}}}$ have the eigendecomposition
\begin{equation}
\label{eq:eigen-decomposition}
\begin{aligned}
    \widetilde{\bm{\mathrm{G}}}\bm{\mathrm{U}} &= \bm{\mathrm{U}}\bm{\Lambda},
    \qquad \bm{\mathrm{U}}^\top\bm{\mathrm{U}}=\bm{\mathrm{I}}_T,\\
    \bm{\Lambda} &= \operatorname{diag}(\lambda_1,\ldots,\lambda_T),\\
    &\lambda_1\geq\cdots\geq\lambda_T\geq0.
\end{aligned}
\end{equation}

From \cref{eq:eigen-decomposition}, we find the leading $K$ eigenvectors attain the trace maximum $\sum_{k=1}^K\lambda_k$.
Since the residuals have zero first rows and $\bm{\mathrm{W}}$ is diagonal, $\widetilde{\bm{\mathrm{G}}}$ has a zero first row and column, so for $1\leq K\leq T-1$ these eigenvectors can be chosen with zero first coordinate and hence satisfy the anchoring constraint.
Thus \cref{eq:energy-maximization-II} is solved, and the optimal temporal basis is:

\begin{equation}
    \label{eq:k-optimal}
    \bm{\Phi}^{\star} = \bm{\mathrm{W}}^{-1/2}\bm{\mathrm{U}}_{:,1:K}.
\end{equation}

Substituting \cref{eq:k-optimal} into \cref{eq:close-form} gives the optimal sample-specific coefficient matrices:

\begin{equation}
    \label{eq:optimal-coefficients}
    (\bm{\mathrm{A}}^i)^{\star} = (\bm{\Phi}^{\star})^\top \bm{\mathrm{W}} \bm{\mathrm{R}}^i.
\end{equation}

Combining \cref{eq:Jstar-III,eq:k-optimal,eq:optimal-coefficients}, the minimum reconstruction error on the sampled trajectories is
\[
\begin{aligned}
    \mathcal J_{\min}(K)
    &= \operatorname{tr}\!\left(\bm{\mathrm{W}}\bm{\mathrm{G}}\right)
       - \sum_{k=1}^{K}\lambda_k\\
    &= \sum_{k=K+1}^{T}\lambda_k.
\end{aligned}
\]
This establishes optimality among shared temporal subspaces of a fixed dimension $K$.
Reconstruction-error bounds under temporal regularity assumptions are derived in \cref{app:error-bound}.

\section{Optimality and Low-Rank Approximation of Shared Global Temporal Basis}
\label{app:it-is-correct}

In this section, we first study the shared temporal representation in continuous time by treating each teacher velocity residual as a function over the full sampling interval $[0,1]$. Then we establish the reconstruction optimality of temporal PCA under finite expected residual energy, and derive the bounds of low-rank approximation under additional temporal regularity assumptions. Therefore,  we are able to relate the formulation to discrete weighted PCA and analyze the oracle reconstruction risk of a frozen basis estimated from finitely many teacher trajectories.

\subsection{Teacher Trajectory Definition}

Assume the model input is:

\begin{equation}
    \label{eq:conditions}
    \xi := (\bm\epsilon,\bm c)\sim P_\xi,
\end{equation}

where $P_\xi$ is the joint distribution of the initial noise and condition, with $\bm\epsilon\sim\mathcal N(\bm0,\mathbf{I}_D)$ and $\bm c\sim P_{\bm c}$.
Denoting $\mathcal C_{\mathrm{cond}}$ for the conditioning space, the teacher velocity field is:

\begin{equation}
    \label{eq:teacher-velocity}
    \bm v_{\theta_{\mathcal T}}:
    \mathbb R^D\times[0,1]\times\mathcal C_{\mathrm{cond}}
    \longrightarrow\mathbb R^D.
\end{equation}

Let $\bm x_\xi$ be a teacher trajectory on $[0,1]$, which satisfies:

\begin{equation}
\label{eq:teacher-trajectory}
\begin{aligned}
    \frac{d}{dt}\bm x_\xi(t)
    &=\bm v_\xi(t)\\
    &=\bm v_{\theta_{\mathcal T}}(\bm x_\xi(t),t,\bm c),\\
    \bm x_\xi(0)&=\bm\epsilon.
\end{aligned}
\end{equation}

Then we define the anchored velocity residual $\bm r_\xi(t) \in \mathbb R^{D}$ as:

\begin{equation}
\label{eq:teacher-residual}
\begin{aligned}
    \bm r_\xi(t)&:=\bm v_\xi(t)-\bm v_\xi(0),\\
    \bm r_\xi(0)&=\bm0.
\end{aligned}
\end{equation}

Then we denote the $d_{th}$ dimension of $\bm r_\xi(t)$ as:

\begin{equation}
    \label{eq:teacher-residual-d}
    r_{\xi,d}(t):=[\bm r_\xi(t)]_d\in\mathbb R,
    \qquad d=1,\ldots,D.
\end{equation}

\subsection{Weighted Reconstruction Error}
Let $w:[0,1]\to(0,\infty)$ be a fixed measurable temporal weight with
$\Omega:=\int_0^1w(t)\,dt<\infty$.
For scalar temporal functions, we have:

\begin{equation}
\label{eq:weight-measure}
\begin{aligned}
    \mathcal H&:=L^2([0,1],w(t)\,dt;\mathbb R),\\
    \langle f,g\rangle_w&:=\int_0^1w(t)f(t)g(t)\,dt,
    \qquad \|f\|_w^2:=\langle f,f\rangle_w.
\end{aligned}
\end{equation}

Here $\mathcal H$ is the space of scalar functions with finite weighted energy. As a consquene, for function $\bm f=(f_1,\ldots,f_D)$, we define the energies as:
\begin{equation}
\label{eq:norm-h}
\begin{aligned}
    \|\bm f\|_w^2=\|\bm f\|_{\mathcal H^D}^2
    &:=\sum_{d=1}^D\|f_d\|_w^2\\
    &=\int_0^1w(t)\|\bm f(t)\|_2^2\,dt.
\end{aligned}
\end{equation}

\begin{assumption}[Finite Expected Residual Energy]
\label{ass:energy}
The residual $\bm r_\xi(t)$ is jointly measurable in the input $\xi$ and time $t$, and
\begin{equation}
\label{eq:expection-of-energy}
    E_0:=\mathbb E_{\xi\sim P_\xi}\|\bm r_\xi\|_w^2<\infty.
\end{equation}
\end{assumption}

We then define the temporal second-moment kernel between two times of sampling, and the operator $\mathcal C$ as:

\begin{equation}
\label{eq:second-moment-operator}
\begin{aligned}
    k(t,s)&:=\mathbb E_\xi\!\left[\bm r_\xi(t)^\top\bm r_\xi(s)\right],\\
    (\mathcal Cf)(t)&:=\int_0^1 k(t,s)w(s)f(s)\,ds,
    \qquad f\in\mathcal H.
\end{aligned}
\end{equation}

Then, for a finite-dimensional temporal subspace $S\subset\mathcal H$, let $P_S$ denote the weighted orthogonal projection. Then we have the reconstruction error as the weighted norm of the closest approximation of $\bm r_\xi$ under the subspace $S$:

\begin{equation}
\label{eq:reconstruction-risk}
    \mathcal E(S):=\mathbb E_\xi\|\bm r_\xi-P_S\bm r_\xi\|_w^2.
\end{equation}

\begin{lemma}[Energy and Projection Identities]
\label{lem:energy-and-projection}
Under Assumption~\ref{ass:energy}, we get $\operatorname{tr}(\mathcal C)=E_0$.
If $\{\psi_k\}_{k=1}^{m}$ is a weighted-orthonormal basis of $S$, then we have:

\begin{equation}
\label{eq:reconstruction-risk-simple}
\begin{aligned}
    \mathcal E(S)
    &=E_0-\mathbb E_\xi\|P_S\bm r_\xi\|_w^2\\
    &=E_0-\sum_{k=1}^{m}\langle\psi_k,\mathcal C\psi_k\rangle_w.
\end{aligned}
\end{equation}

Thus minimizing reconstruction error is equivalent to maximizing the residual energy captured by the temporal subspace.
\end{lemma}

\begin{proof}
The Cauchy--Schwarz inequality and Assumption~\ref{ass:energy} ensure that \cref{eq:second-moment-operator} defines a bounded operator on $\mathcal H$ with $\|\mathcal Cf\|_w\leq E_0\|f\|_w$. So for $f,g \in \mathcal H$, we have:

\begin{equation}
\label{eq:derivation-0}
    \langle f,\mathcal Cg\rangle_w
    =\mathbb E_\xi\sum_{d=1}^D
      \langle f,r_{\xi,d}\rangle_w\langle r_{\xi,d},g\rangle_w.
\end{equation}

Then for an orthonormal basis $\{e_j\}$ of $\mathcal H$, we have:

\begin{equation}
\label{eq:trace-c-t}
\begin{aligned}
    \sum_j\langle e_j,\mathcal Ce_j\rangle_w
    &=\mathbb E_\xi\sum_{d=1}^D\sum_j
      |\langle e_j,r_{\xi,d}\rangle_w|^2\\
    &=\mathbb E_\xi\sum_{d=1}^D\|r_{\xi,d}\|_w^2=E_0.
\end{aligned}
\end{equation}

Equation~\ref{eq:derivation-0} shows $\langle f,\mathcal Cg\rangle_w=\langle g,\mathcal Cf\rangle_w$ and $\langle f,\mathcal Cf\rangle_w\geq0$.
With \cref{eq:trace-c-t}, we establish that $\mathcal C$ is positive, self-adjoint, and trace class with trace $E_0$.

Next, we compute the energy captured by a fixed shared subspace $S$. Let $\{\psi_k\}_{k=1}^{m}$ be its weighted-orthonormal basis. For each dimension $d$, orthogonal projection gives:

\begin{equation}
    P_S r_{\xi,d} = \sum_{k=1}^{m} \psi_k\langle\psi_k,r_{\xi,d}\rangle_w.
\end{equation}

The basis functions have weighted norm equal to one and are mutually orthogonal.
Thus we have:

\begin{equation}
    \begin{aligned}
        \|P_S\bm r_\xi\|_w^2 &=\sum_{d=1}^{D}\left\| \sum_{k=1}^{m}\psi_k\langle\psi_k,r_{\xi,d}\rangle_w
        \right\|_w^2 \\
        &=
        \sum_{d=1}^{D}\sum_{k=1}^{m}
        |\langle\psi_k,r_{\xi,d}\rangle_w|^2.
    \end{aligned}
\end{equation}

Applying \cref{eq:derivation-0} with $f=g=\psi_k$ and summing over $k$ yields:

\begin{equation}
    \begin{aligned}
        \mathbb E_\xi\|P_S\bm r_\xi\|_w^2
        &=
        \sum_{k=1}^{m}
        \mathbb E_\xi\sum_{d=1}^{D}
        |\langle\psi_k,r_{\xi,d}\rangle_w|^2\\
        &=
        \sum_{k=1}^{m}
        \langle\psi_k,\mathcal C\psi_k\rangle_w.
    \end{aligned}
\end{equation}

Finally, because $r_{\xi,d}-P_Sr_{\xi,d}$ is orthogonal to every function in $S$, we have:

\begin{equation}
    \|r_{\xi,d}\|_w^2 = \|r_{\xi,d}-P_Sr_{\xi,d}\|_w^2 + \|P_Sr_{\xi,d}\|_w^2.
\end{equation}

Summing over $d$ and taking expectations gives
\[
\begin{aligned}
\mathcal E(S)
&=
E_0-\mathbb E_\xi\|P_S\bm r_\xi\|_w^2\\
&=
E_0-\sum_{k=1}^{m}
\langle\psi_k,\mathcal C\psi_k\rangle_w,
\end{aligned}
\]
which proves \cref{eq:reconstruction-risk-simple}.
\end{proof}

\subsection{Optimal Shared Temporal Subspace}
\label{app:optimum-temporal-basis}

Let $\lambda_1 \geq \lambda_2 \geq \cdots \geq0$ denote the eigenvalues of the continuous operator $\mathcal C$ with weighted-orthonormal eigenfunctions $\phi_j$. If fewer than $K$ eigenvalues are positive, pad the sequence with zeros and complete the eigenfunctions with weighted-orthonormal eigenfunctions with padded indices. Then 
set $S_0=\{0\}$ and $\mathcal E_0 = E_0$. We have:

\begin{lemma}[Optimal Shared Temporal Subspace]
\label{lem:shared-temporal-subspace}
Under Assumption~\ref{ass:energy}, for any integer $K\geq1$, the shared subspace
$S_K=\operatorname{span}\{\phi_1,\ldots,\phi_K\}$ satisfies
\begin{equation}
\label{eq:error-sk}
\begin{aligned}
    \mathcal E_K
    &:=\mathcal E(S_K)
      =\min_{\substack{S\subset\mathcal H\\\dim S=K}}\mathcal E(S)\\
    &=\sum_{j>K}\lambda_j.
\end{aligned}
\end{equation}
For every input, its oracle coefficients and reconstructed velocity are
\begin{equation}
\label{eq:basis-orcale}
\begin{aligned}
    \bm a_{\xi,k}^{\star}
    &=\int_0^1w(t)\phi_k(t)\bm r_\xi(t)\,dt\in\mathbb R^D,\\
    \bm v_{\xi}(t) &=\bm v_\xi(0)+\sum_{k=1}^K\phi_k(t)\bm a_{\xi,k}^{\star}.
\end{aligned}
\end{equation}
\end{lemma}

\begin{proof}
Let $S\subset\mathcal H$ be any $K$-dimensional subspace with a weighted-orthonormal basis $\{\psi_k\}_{k=1}^K$. For each $j$, we define $\theta_j:=\sum_{k=1}^K|\langle\psi_k,\phi_j\rangle_w|^2$ as the squared weighted norm of the projection of $\phi_j$ onto $S$. According to Bessel's inequality, we have  $0\leq\theta_j\leq1$ and $\sum_j\theta_j\leq K$. By using the spectral decomposition of $\mathcal C$ and the nonincreasing ordering of its eigenvalues, we have:

\begin{equation}
\label{eq:projection-operator}
\begin{aligned}
    \sum_{k=1}^K\langle\psi_k,\mathcal C\psi_k\rangle_w
    &=\sum_j\lambda_j\theta_j \\
    &\leq\sum_{j=1}^K(\lambda_j-\lambda_K)\theta_j+K\lambda_K \\
    &\leq\sum_{j=1}^K\lambda_j.
\end{aligned}
\end{equation}

Equality for \cref{eq:projection-operator} is attained by $S=S_K$. Combining Lemma~\ref{lem:energy-and-projection} with $\sum_j\lambda_j = E_0$ proves \cref{eq:error-sk}.

For the coefficient, the weighted orthonormality gives $P_{S_K}\bm r_\xi=\sum_{k=1}^K\phi_k\bm a_{\xi,k}^{\star}$. And $\bm r_\xi-P_{S_K}\bm r_\xi$ is orthogonal to $S_K$. Consequently, for arbitrary vectors $\bm b_1,\ldots,\bm b_K\in\mathbb R^D$ we have:

\begin{equation}
\label{eq:best-b}
\begin{aligned}
    \left\|\bm r_\xi-\sum_{k=1}^K\phi_k\bm b_k\right\|_w^2
    &=\|\bm r_\xi-P_{S_K}\bm r_\xi\|_w^2\\
    &\quad+\sum_{k=1}^K\|\bm b_k-\bm a_{\xi,k}^{\star}\|_2^2.
\end{aligned}
\end{equation}

Therefore, \cref{eq:basis-orcale} minimizes reconstruction error under the fixed basis.
\end{proof}

\subsection{Global Low-Rank Approximation Bounds}
\label{app:error-bound}

Given a partition $0=t_0<\cdots<t_L=1$ shared across teacher trajectories, we define the disjoint windows $\mathcal T_\ell=[t_{\ell-1},t_\ell)$ for $\ell < L$ and $\mathcal T_L=[t_{L-1},1]$. thus get the disjoint windows as: $\Delta\mathcal T_\ell := t_\ell - t_{\ell-1}$ and $\omega_\ell:=\int_{\mathcal T_\ell}w(t)\,dt$. Then, for an integer $\nu\geq1$, let $\bm r_\xi^{(\nu)}(t):=\partial_t^\nu\bm r_\xi(t)$ be the $\nu_{th}$ time derivative, and set $\bm r_\xi^{(0)}:=\bm r_\xi$.
All residuals and time derivatives used below are measurable functions of $(\xi,t)$.

\begin{assumption}[Finite-order regularity]
\label{ass:finite-order}
Given $\nu \geq 1$, we assume the expectation of the upper bound energy of the residual $\bm r_{\xi}$ on each window is bounded, which is shown as:

\begin{equation}
\label{b-ln}
 B_{\ell,\nu}^2:=\mathbb E_\xi
 \sup_{t\in\mathcal T_\ell}
 \|\bm r_\xi^{(\nu)}(t)\|_2^2<\infty,
 \qquad \ell=1,\ldots,L.
\end{equation}
\end{assumption}

\begin{lemma}[Global error bound]
\label{lem:global-error-bound}
Under Assumptions~\ref{ass:energy} and \ref{ass:finite-order}, we have the error $\mathcal E_{L\nu}$
\begin{equation}
\label{error-bound}
\begin{aligned}
 \mathcal E_{L\nu}
 &=\sum_{j>L\nu}\lambda_j\\
 &\leq\sum_{\ell=1}^L
 \omega_\ell\frac{(\Delta\mathcal T_\ell)^{2\nu}}{(\nu!)^2}
 B_{\ell,\nu}^2.
\end{aligned}
\end{equation}
\end{lemma}

\begin{proof}
Let $\mathcal P_{L,\nu}$ be the shared scalar temporal space whose functions are polynomials of degree at most $\nu - 1$ on each window, so:

\begin{equation}
\label{determinate-subspace}
 \dim \mathcal P_{L,\nu} = L\nu.
\end{equation}

Here the polynomials determine the function values on the disjoint windows. For a trajectory $\xi$, we approximate the residual on each window by its Taylor polynomial at the window's left endpoint, which is shown as:

\begin{equation}
\label{tayor}
 \bm T_\xi(t):=\sum_{r=0}^{\nu-1}
 \frac{\bm r_\xi^{(r)}(t_{\ell-1})}{r!}(t-t_{\ell-1})^r,
 \qquad t\in\mathcal T_\ell.
\end{equation}

The integral form of the Taylor equation is:

\begin{equation}
\label{fundamental-calculus}
 \bm r_\xi(t)-\bm T_\xi(t)
 =\frac1{(\nu-1)!}\int_{t_{\ell-1}}^t
 (t-s)^{\nu-1}\bm r_\xi^{(\nu)}(s)\,ds.
\end{equation}

Taking norms and integrating the scalar factor. we have:

\begin{equation}
\label{eq:tri-inequal}
 \|\bm r_\xi(t)-\bm T_\xi(t)\|_
 \leq\frac{(t-t_{\ell-1})^\nu}{\nu!}
 \sup_{u\in\mathcal T_\ell}
 \|\bm r_\xi^{(\nu)}(u)\|_2.
\end{equation}

After squaring, integrating with weight $w$, we take the exptecation as:

\begin{equation}
\label{eq:tri-inequal-b}
    \begin{aligned}
         &\mathbb E_\xi\int_{\mathcal T_\ell}
         w(t)\|\bm r_\xi(t)-\bm T_\xi(t)\|_2^2\,dt\\
         &\qquad\leq\omega_\ell
         \frac{(\Delta\mathcal T_\ell)^{2\nu}}{(\nu!)^2}
         B_{\ell,\nu}^2.
    \end{aligned}
\end{equation}

Each coordinate of $\bm T_\xi$ belongs to $\mathcal P_{L,\nu}$.
Orthogonal projection gives the best approximation within this space, while population PCA gives the best shared space of the same dimension. As a result:
\begin{equation}
    \label{eq:linking-inequality}
    \mathcal E_{L\nu} \leq \mathcal E(\mathcal P_{L,\nu}) \leq \mathbb E_\xi \|\bm r_\xi-\bm T_\xi\|_w^2.
\end{equation}

From \cref{eq:linking-inequality}, we have:

\begin{equation}
\label{eq:error-supp}
 \mathcal E_{L\nu}
 \leq\sum_{\ell=1}^L
 \omega_\ell\frac{(\Delta\mathcal T_\ell)^{2\nu}}{(\nu!)^2}
 B_{\ell,\nu}^2.
\end{equation}
Combining with \cref{eq:error-sk}, we complete the proof.
\end{proof}

\paragraph{Finite-smoothness.}
Suppose the the residual has continuous time derivatives up to order $\nu$ on $[0,1]$. For $K \geq \nu$, if $L=\lfloor K/\nu \rfloor$. Under Assumption~\ref{ass:energy}, applying the preceding error bound to the whole interval, we get:

\begin{equation}
\label{eq:epsilion}
 \mathcal E_K
 \leq\frac{\Omega B_\nu^2}{(\nu!)^2}
 \left\lfloor\frac K\nu\right\rfloor^{-2\nu}
 =O(K^{-2\nu}),
 \qquad \Omega:=\int_0^1w(t)\,dt.
\end{equation}

\begin{assumption}[All-order factorial derivative bound]
\label{ass:uniform-analytic-bound}
Keep the partition fixed and assume Assumption~\ref{ass:finite-order} holds for every integer $\nu\geq1$.
For each window, there are constants $0\leq M_\ell<\infty$ and $\Delta\mathcal T_\ell<\rho_\ell<\infty$ which are independent of the derivative order $\nu$, such that
\begin{equation}
\label{ass:Bln}
 B_{\ell,\nu}\leq M_\ell\nu!\rho_\ell^{-\nu}, \qquad \nu \geq 1.
\end{equation}
\end{assumption}

This condition controls how the derivative bounds grow with their order. Then we have:

\begin{corollary}[Exponential error bound and logarithmic basis dimension]
\label{cor:exp-reconstruction}
Under Assumptions~\ref{ass:energy} and \ref{ass:uniform-analytic-bound}, define $M\geq0$ and $q$ by

\begin{equation}
\label{eq:q-m2}
 q:=\max_\ell\frac{\Delta\mathcal T_\ell}{\rho_\ell}\in(0,1),
 \qquad M^2:=\sum_{\ell=1}^L\omega_\ell M_\ell^2.
\end{equation}

For every integer $K\geq L$, we have:

\begin{equation}
\label{eq:epsilion-k}
 \mathcal E_K\leq M^2q^{2\lfloor K/L\rfloor}.
\end{equation}

If $M > 0$ and $0 < \varepsilon < M$, a sufficient condition for $\mathcal E_K^{1/2}\leq\varepsilon$ is:

\begin{equation}
\label{eq:K-number}
 K \geq L\max\left\{1, \left\lceil\frac{\log(M/\varepsilon)}{|\log q|}\right\rceil\right\}.
\end{equation}

Thus, with the partition and regularity constants fixed, we have:

\begin{equation}
\label{eq:k-epsilion}
    \begin{aligned}
     K_\varepsilon
     &:=\min\{K\in\mathbb N: \mathcal E_K\leq\varepsilon^2\}\\
     &=O(\log(1/\varepsilon)),\qquad\varepsilon\downarrow0,
    \end{aligned}
\end{equation}
\end{corollary}

\begin{proof}
Substituting \cref{ass:Bln} into \cref{eq:error-supp}, we have:

\begin{equation}
\label{eq:ln-epsilion}
 \mathcal E_{L\nu}
 \leq\sum_{\ell=1}^L\omega_\ell M_\ell^2
 \left(\frac{\Delta\mathcal T_\ell}{\rho_\ell}\right)^{2\nu}
 \leq M^2q^{2\nu}.
\end{equation}

For $K\geq L$, let $\nu=\lfloor K/L\rfloor\geq1$. Increasing the subspace dimension doesn't increase the minimum reconstruction error, so

\begin{equation}
\label{eq:error-k-epsilion}
 \mathcal E_K\leq\mathcal E_{L\nu}
 \leq M^2q^{2\nu}
 =M^2q^{2\lfloor K/L\rfloor}.
\end{equation}

For $E_0>0$, a relative squared-error tolerance $\delta\in(0,1)$ for which $\delta = \frac{\varepsilon^2}{E_0}$, then we have:

\begin{equation}
\label{eq:error-bounds}
\begin{aligned}
     r_{\min}(\delta)
     &:=\min\{K\in\mathbb N_0:\mathcal E_K\leq\delta E_0\}\\
     &=O(\log(1/\delta)),\qquad\delta\downarrow0.
\end{aligned}
\end{equation}

\end{proof}

\subsection{Discrete Weighted PCA and Empirical Estimation}

We now connect the continuous representation to the sampled trajectories used in practice. Denoting the scheduling time grid $0 = t_0 < \cdots < t_T = 1$ with $T$ Euler updates.

Then, let $\mathbf R_\xi \in \mathbb R^{T\times D}$ within each row $(\mathbf R_\xi)_{j,:} = \bm r_\xi(t_j)^\top$, and define $\mathbf Z_\xi := \mathbf W^{1/2}\mathbf R_\xi$. Assume these samples are measurable and $\mathbb E_\xi\|\mathbf Z_\xi\|_{\mathrm F}^2<\infty$. For a basis $\bm\Phi\in\mathbb R^{T\times K}$ which satisfy $\bm\Phi^\top\mathbf W\bm\Phi=\mathbf I_K$ and initial-time anchoring, with $1 \leq K \leq T-1$, the oracle coefficients are

\begin{equation}
\label{eq:optimial-parameter}
\mathbf A_\xi^\star=\bm\Phi^\top\mathbf W\mathbf R_\xi.
\end{equation}

Then, for the windows in \cref{app:error-bound}, we define $\omega_{\ell,T}:=\sum_{j:t_j\in\mathcal T_\ell}w_j$. Under the assumption~\ref{ass:finite-order}, sampled polynomials from $\mathcal P_{L,\nu}$ form an anchored comparison space of dimension at most $L\nu$. Then from the discrete PCA optimality and \cref{eq:tri-inequal}, we have:

\begin{equation}
    \label{eq:lambda-t}
    \sum_{j=L\nu+1}^{T}\lambda_{T,j} \leq \sum_{\ell=1}^L\omega_{\ell,T}\frac{(\Delta\mathcal T_\ell)^{2\nu}}{(\nu!)^2}B_{\ell,\nu}^2.
\end{equation}

For $N$ teacher inputs, write $\mathbf R^n:=\mathbf R_{\xi_n}$. Their empirical second-moment matrix and learned basis are

\begin{equation}
\label{eq:gn-phi}
    \begin{aligned}
        \widehat{\mathbf G}_N
        &=\frac1N\mathbf W^{1/2}
          \left(\sum_{n=1}^N\mathbf R^n(\mathbf R^n)^\top\right)
          \mathbf W^{1/2},\\
        \widehat{\bm\Phi}_K&=\mathbf W^{-1/2}\widehat{\mathbf U}_K,
    \end{aligned}
\end{equation}

where $\widehat{\mathbf U}_K$ contains the leading $K$ orthonormal eigenvectors. Since $\widehat{\mathbf G}_N=N^{-1}\mathbf W^{1/2}\mathbf G\mathbf W^{1/2}$, the factor $1 / N$ changes eigenvalues but not the learned subspace. With the same choice of eigenvectors, $\widehat{\mathbf U}_K$ and $\widehat{\bm\Phi}_K$ coincide with $\mathbf U_K$ and $\bm\Phi^\star$ in the main text respectively.

\subsection{Reconstruction Risk on Unseen Trajectories}

Next we analysis the error bounds of oracle reconstruction on an unseen trajectory after fitting and freezing the basis. let the input be:

\begin{equation}
    \label{eq:sampled-trajectories}
    \mathcal S_N=(\xi_1,\ldots,\xi_N), \qquad \xi_n\overset{\mathrm{i.i.d.}}{\sim}P_\xi
\end{equation}

then let $\xi^\star \sim P_\xi$ be independent of $\mathcal S_N$. For a rank-$K$ Euclidean orthogonal projector $\mathbf P$ in whitened coordinates, we define:

\begin{equation}
\label{eq:epsilion-p}
\begin{aligned}
    \mathcal E_T(\mathbf P)
    &:=\mathbb E_{\xi^\star}
    \|(\mathbf I_T-\mathbf P)\mathbf W^{1/2}\mathbf R_{\xi^\star}\|_{\mathrm F}^2\\
    &=\operatorname{tr}(\mathbf G_T)-\operatorname{tr}(\mathbf P\mathbf G_T).
\end{aligned}
\end{equation}

The expectation is conditional on the training sample when $\mathbf P$ is learned. For $\mathbf P=\mathbf W^{1/2}\bm\Phi\bm\Phi^\top\mathbf W^{1/2}$, this is exactly the weighted reconstruction risk of the $\mathbf W$-orthonormal basis $\bm\Phi$.

Then, let $\mathbf U_{T,K}$ be the leading $K$ orthonormal eigenvectors of $\mathbf G_T$, and denote $\mathbf P_{T,K}=\mathbf U_{T,K}\mathbf U_{T,K}^\top$ and $\widehat{\mathbf P}_K=\widehat{\mathbf U}_K\widehat{\mathbf U}_K^\top$ for the population and empirical projectors. Both of them use the anchored eigenvector in \cref{app:solve}. Here $\|\mathbf A\|_{\mathrm{op}}$ denotes the largest singular value of $\mathbf A$. then we have:

\begin{proposition}[Reconstruction Error of the Learned Basis]
\label{prop:your-proposition}
For every training sample:

\begin{equation}
\label{eq:epsilionk}
    \begin{aligned}
    0&\leq\mathcal E_T(\widehat{\mathbf P}_K)-\mathcal E_T(\mathbf P_{T,K})\\
    &\leq2K\|\widehat{\mathbf G}_N-\mathbf G_T\|_{\mathrm{op}}.
    \end{aligned}
\end{equation}

If $V_T:=\mathbb E_\xi\|\mathbf Z_\xi\mathbf Z_\xi^\top-\mathbf G_T\|_{\mathrm F}^2<\infty$, then

\begin{equation}
\label{eq:fit-error-k}
    \mathbb E_{\mathcal S_N}\mathcal E_T(\widehat{\mathbf P}_K)
    \leq\sum_{j>K}\lambda_{T,j}+2K\sqrt{V_T/N}.
\end{equation}

\end{proposition}

\begin{proof}
Let $\bm\Delta:=\widehat{\mathbf G}_N-\mathbf G_T$. Population PCA optimality gives $\mathcal E_T(\mathbf P_{T,K})=\sum_{j>K}\lambda_{T,j}$.And empirical PCA optimality leads to:

\begin{align*}
\mathcal E_T(\widehat{\mathbf P}_K)-\mathcal E_T(\mathbf P_{T,K})
&\leq\operatorname{tr}[(\widehat{\mathbf P}_K-\mathbf P_{T,K})\bm\Delta]\\
&\leq2K\|\bm\Delta\|_{\mathrm{op}},
\end{align*}

because $|\operatorname{tr}(\mathbf P\bm\Delta)|\leq K\|\bm\Delta\|_{\mathrm{op}}$ for rank-$K$ projector. Which proves \cref{eq:epsilionk}.

For the expectation bound, let $\mathbf Y_n:=\mathbf Z_{\xi_n}\mathbf Z_{\xi_n}^\top-\mathbf G_T$, so $\bm\Delta=N^{-1}\sum_n\mathbf Y_n$. These matrices are independent and centered. Their cross terms therefore vanish and we have:

\begin{equation}
    \mathbb E_{\mathcal S_N}\|\bm\Delta\|_{\mathrm F}^2
    =\frac1{N^2}\sum_{n=1}^N\mathbb E\|\mathbf Y_n\|_{\mathrm F}^2
    =\frac{V_T}{N}.
\end{equation}

Since $\|\bm\Delta\|_{\mathrm{op}}\leq\|\bm\Delta\|_{\mathrm F}$, Cauchy--Schwarz yields $\mathbb E_{\mathcal S_N}\|\bm\Delta\|_{\mathrm{op}}\leq\sqrt{V_T/N}$. Taking expectations in \cref{eq:epsilionk} and adding the population spectral tail proves \cref{eq:fit-error-k}.
\end{proof}

\section{Implementation details.}
\label{app:implementation-details}

\paragraph{Student architecture.}
We fine-tune the model with rank-256 LoRA adapters to the query, key, and value projections
of the SANA-1.6B backbone. The trajectory prediction head uses six shared residual blocks followed by a two-block initial-velocity branch and a six-block coefficient branch. The coefficient branch has four separate output convolutions corresponding to four temporal basis functions.

\paragraph{Optimization.}
We optimize the LoRA adapters and prediction head with AdamW using $(\beta_1,\beta_2)=(0.9,0.95)$ and zero weight decay. The LoRA learning rate warms up to $5\times10^{-5}$ after 1,000 student updates and then stays constant. The head learning rate warms up to $3\times10^{-4}$ over 500 updates and then follows a cosine schedule toward $3\times10^{-5}$. We clip the gradient norms of the adapters and head to 1 and 5, respectively. All reported results for the main checkpoint use EMA weights with a decay rate of $0.999$.

\paragraph{Supervision and training schedule.}
We use four-step multi-anchor training from the first update, with
sampling times $(0,\tfrac14,\tfrac12,\tfrac34,1)$ in the generation-time
convention. At each update, we distribute 24 paired trajectories
evenly across the four starting anchors. The multi-interval loss
$\mathcal L_{\rm multi}$ applies the four interval constraints
(E2--E5) to the prediction from the initial noise. The endpoint
loss $\mathcal L_{\rm end}$ compares the terminal latent reconstructed
from each selected anchor with the corresponding teacher endpoint.
We weight the two losses by $0.375$ each.

After 8,500 student updates, we warm up the discriminator for 500
updates with the student frozen. We then take five discriminator
updates per student update and linearly increase the student-side
adversarial weight from 0 to 2 over 1,000 student updates. The weight
stays at 2 for the rest of training. The final checkpoint uses
12,000 student updates and 18,000 discriminator updates.

\section{Additional Quantitative Results}
\label{app:additional-quantitative-results}

\subsection{Further Comparision Studys}

As shown in Table \cref{tab:additional-quantitative-results}, we further evaluate the performance of the distilled student model by quantitatively measuring the results via the dimensions of human preference, image-text alignment, and world consistency. We not only report the test evaluation score, but also report the gap in evaluation score between the teacher and student model which is denoted as $\Delta$. From the table We find that although Basisflow failed to achieve the highest scores and the highest rank along these dimensions, it shows high consistency with the teacher model on human preference and image-text alignment on the LAION dataset. However, Basisflow doesn't show the advantage on the COCO-2014 dataset. Since from the \cref{{sec:orcale-evaluation}}, we show the high reconstruction accuracy of the teacher trajectory by the Basis; the problem comes from the domain shift brought by the GAN loss.

\begin{table*}[t]
    \centering
    \caption{Additional evaluation across four dimensions.
    The SANA-1.6B teacher uses 50 sampling steps with CFG scale 4.5
    and is included as a reference.
    Gray parentheses below each student score show the absolute teacher gap
    $\Delta=|s-s_{\mathrm T}|$ ($\downarrow$) between the score of teacher and student. The Rank cell gives the mean raw-score rank on the first line and the mean $\Delta$ rank in parentheses on the second. Bold marks the best student scores and lowest mean ranks. The Basisflow }
    \label{tab:additional-quantitative-results}
    \scriptsize
    \setlength{\tabcolsep}{1.3pt}
    \renewcommand{\arraystretch}{1.08}
    \definecolor{meanrankgreen}{RGB}{0,102,51}
    \newcommand{\teachergapcell}[2]{\shortstack{#1\\[-1pt]{\scriptsize\color{gray}($\Delta{=}#2$)}}}
    \newcommand{\teachergaprankcell}[2]{\shortstack{#1\\[-1pt]{\scriptsize\textcolor{meanrankgreen}{(#2)}}}}
    \begin{tabular*}{\textwidth}{@{\extracolsep{\fill}}l*{12}{c}@{}}
        \toprule
        & \multicolumn{2}{c}{Aesthetic quality}
        & \multicolumn{5}{c}{Human preference}
        & \multicolumn{3}{c}{Image--text alignment}
        & \multicolumn{2}{c}{World consistency} \\
        \cmidrule(lr){2-3}
        \cmidrule(lr){4-8}
        \cmidrule(lr){9-11}
        \cmidrule(lr){12-13}
        Method
        & \shortstack{Aesthetic\\Score $\uparrow$}
        & \textcolor{meanrankgreen}{\shortstack{Mean\\Rank $\downarrow$}}
        & PickScore $\uparrow$
        & HPSv2 $\uparrow$
        & ImageReward $\uparrow$
        & UnifiedReward $\uparrow$
        & \textcolor{meanrankgreen}{\shortstack{Mean\\Rank $\downarrow$}}
        & CLIPScore $\uparrow$
        & VQAScore $\uparrow$
        & \textcolor{meanrankgreen}{\shortstack{Mean\\Rank $\downarrow$}}
        & TerraVis $\uparrow$
        & \textcolor{meanrankgreen}{\shortstack{Mean\\Rank $\downarrow$}} \\
        \midrule

        \multicolumn{13}{@{}l}{\textbf{LAION-Aesthetic Held-out 5K}} \\
        \addlinespace[2pt]

        Teacher (50-step)
        & 6.42 & 
        & 19.91 & 24.44 & 0.62 & 2.93
        & 
        & 0.24 & 0.72 & 
        & 0.397 &  \\
        \midrule

        SDXL-Lightning
        & \teachergapcell{6.35}{0.07} & \teachergaprankcell{\textcolor{meanrankgreen}{8.00}}{7.00}
        & \teachergapcell{19.17}{0.74} & \teachergapcell{23.63}{0.81} & \teachergapcell{0.33}{0.29} & \teachergapcell{2.71}{0.22}
        & \teachergaprankcell{\textcolor{meanrankgreen}{7.25}}{7.25}
        & \teachergapcell{0.23}{0.01} & \teachergapcell{0.69}{0.03} & \teachergaprankcell{\textcolor{meanrankgreen}{7.50}}{7.00}
        & \teachergapcell{0.413}{0.016} & \teachergaprankcell{\textcolor{meanrankgreen}{2.00}}{2.00} \\

        $\pi$-Flow
        & \teachergapcell{6.40}{0.02} & \teachergaprankcell{\textcolor{meanrankgreen}{6.00}}{2.50}
        & \teachergapcell{19.86}{0.05} & \teachergapcell{23.99}{0.45} & \teachergapcell{0.55}{0.07} & \teachergapcell{2.92}{0.01}
        & \teachergaprankcell{\textcolor{meanrankgreen}{4.50}}{3.88}
        & \teachergapcell{\textbf{0.24}}{0.00} & \teachergapcell{\textbf{0.73}}{0.01}
        & \teachergaprankcell{\textcolor{meanrankgreen}{\textbf{1.00}}}{3.00}
        & \teachergapcell{0.377}{0.020} & \teachergaprankcell{\textcolor{meanrankgreen}{4.00}}{3.00} \\

        MFD
        & \teachergapcell{6.40}{0.02} & \teachergaprankcell{\textcolor{meanrankgreen}{7.00}}{2.50}
        & \teachergapcell{19.26}{0.65} & \teachergapcell{23.20}{1.24} & \teachergapcell{0.18}{0.44} & \teachergapcell{2.67}{0.26}
        & \teachergaprankcell{\textcolor{meanrankgreen}{7.75}}{7.75}
        & \teachergapcell{0.23}{0.01} & \teachergapcell{0.71}{0.01} & \teachergaprankcell{\textcolor{meanrankgreen}{6.50}}{5.00}
        & \teachergapcell{0.282}{0.115} & \teachergaprankcell{\textcolor{meanrankgreen}{7.00}}{7.00} \\

        LADD
        & \teachergapcell{6.47}{0.05} & \teachergaprankcell{\textcolor{meanrankgreen}{4.00}}{4.00}
        & \teachergapcell{19.34}{0.57} & \teachergapcell{24.25}{0.19} & \teachergapcell{0.62}{0.00} & \teachergapcell{2.85}{0.08}
        & \teachergaprankcell{\textcolor{meanrankgreen}{4.25}}{3.75}
        & \teachergapcell{0.23}{0.01} & \teachergapcell{0.69}{0.03} & \teachergaprankcell{\textcolor{meanrankgreen}{6.50}}{7.00}
        & \teachergapcell{0.209}{0.188} & \teachergaprankcell{\textcolor{meanrankgreen}{8.00}}{8.00} \\

        SenseFlow
        & \teachergapcell{\textbf{6.53}}{0.11}
        & \teachergaprankcell{\textcolor{meanrankgreen}{\textbf{1.00}}}{8.00}
        & \teachergapcell{\textbf{20.06}}{0.15} & \teachergapcell{24.13}{0.31} & \teachergapcell{0.63}{0.01} & \teachergapcell{\textbf{2.94}}{0.01}
        & \teachergaprankcell{\textcolor{meanrankgreen}{2.00}}{3.25}
        & \teachergapcell{0.24}{0.00} & \teachergapcell{0.71}{0.01} & \teachergaprankcell{\textcolor{meanrankgreen}{3.50}}{3.00}
        & \teachergapcell{\textbf{0.468}}{0.071} & \teachergaprankcell{\textcolor{meanrankgreen}{\textbf{1.00}}}{6.00} \\

        AYF (FastGen)
        & \teachergapcell{6.42}{0.00} & \teachergaprankcell{\textcolor{meanrankgreen}{5.00}}{\textbf{1.00}}
        & \teachergapcell{19.47}{0.44} & \teachergapcell{23.83}{0.61} & \teachergapcell{0.46}{0.16} & \teachergapcell{2.79}{0.14}
        & \teachergaprankcell{\textcolor{meanrankgreen}{5.75}}{5.75}
        & \teachergapcell{0.23}{0.01} & \teachergapcell{0.70}{0.02} & \teachergaprankcell{\textcolor{meanrankgreen}{5.50}}{6.25}
        & \teachergapcell{0.396}{0.001} & \teachergaprankcell{\textcolor{meanrankgreen}{3.00}}{\textbf{1.00}} \\

        DMD2
        & \teachergapcell{6.48}{0.06} & \teachergaprankcell{\textcolor{meanrankgreen}{3.00}}{5.50}
        & \teachergapcell{19.90}{0.01} & \teachergapcell{\textbf{24.58}}{0.14} & \teachergapcell{\textbf{0.67}}{0.05} & \teachergapcell{2.94}{0.01}
        & \teachergaprankcell{\textcolor{meanrankgreen}{\textbf{1.50}}}{2.38}
        & \teachergapcell{0.24}{0.00} & \teachergapcell{0.71}{0.01} & \teachergaprankcell{\textcolor{meanrankgreen}{3.50}}{3.00}
        & \teachergapcell{0.358}{0.039} & \teachergaprankcell{\textcolor{meanrankgreen}{5.00}}{4.00} \\

        \midrule
        \textbf{BasisFlow (ours)}
        & \teachergapcell{6.48}{0.06} & \teachergaprankcell{\textcolor{meanrankgreen}{2.00}}{5.50}
        & \teachergapcell{19.87}{0.04} & \teachergapcell{24.39}{0.05} & \teachergapcell{0.61}{0.01} & \teachergapcell{2.92}{0.01}
        & \teachergaprankcell{\textcolor{meanrankgreen}{3.00}}{\textbf{2.00}}
        & \teachergapcell{0.24}{0.00} & \teachergapcell{0.72}{0.00} & \teachergaprankcell{\textcolor{meanrankgreen}{2.00}}{\textbf{1.75}}
        & \teachergapcell{0.340}{0.057} & \teachergaprankcell{\textcolor{meanrankgreen}{6.00}}{5.00} \\

        \midrule
        \multicolumn{13}{@{}l}{\textbf{COCO 2014 (30K)}} \\
        \addlinespace[2pt]

        Teacher (50-step)
        & 5.80 & 
        & 22.78 & 29.84 & 1.02 & 2.93
        & 
        & 0.27 & 0.89 & 
        & 0.075 & \\
        \midrule

        SDXL-Lightning
        & \teachergapcell{5.81}{0.01} & \teachergaprankcell{\textcolor{meanrankgreen}{4.00}}{3.00}
        & \teachergapcell{21.87}{0.91} & \teachergapcell{28.74}{1.10} & \teachergapcell{0.68}{0.34} & \teachergapcell{3.67}{0.74}
        & \teachergaprankcell{\textcolor{meanrankgreen}{6.25}}{5.50}
        & \teachergapcell{0.26}{0.01} & \teachergapcell{0.85}{0.04} & \teachergaprankcell{\textcolor{meanrankgreen}{6.00}}{5.50}
        & \teachergapcell{0.063}{0.012} & \teachergaprankcell{\textcolor{meanrankgreen}{6.00}}{5.00} \\

        $\pi$-Flow
        & \teachergapcell{5.76}{0.04} & \teachergaprankcell{\textcolor{meanrankgreen}{8.00}}{6.00}
        & \teachergapcell{22.61}{0.17} & \teachergapcell{29.51}{0.33} & \teachergapcell{\textbf{0.96}}{0.06} & \teachergapcell{\textbf{3.95}}{1.02}
        & \teachergaprankcell{\textcolor{meanrankgreen}{2.25}}{4.00}
        & \teachergapcell{\textbf{0.27}}{0.00} & \teachergapcell{\textbf{0.88}}{0.01}
        & \teachergaprankcell{\textcolor{meanrankgreen}{\textbf{1.00}}}{\textbf{1.25}}
        & \teachergapcell{0.080}{0.005} & \teachergaprankcell{\textcolor{meanrankgreen}{2.00}}{3.00} \\

        MFD
        & \teachergapcell{\textbf{5.99}}{0.19}
        & \teachergaprankcell{\textcolor{meanrankgreen}{\textbf{1.00}}}{8.00}
        & \teachergapcell{21.58}{1.20} & \teachergapcell{27.66}{2.18} & \teachergapcell{0.42}{0.60} & \teachergapcell{3.49}{0.56}
        & \teachergaprankcell{\textcolor{meanrankgreen}{8.00}}{6.25}
        & \teachergapcell{0.25}{0.02} & \teachergapcell{0.82}{0.07} & \teachergaprankcell{\textcolor{meanrankgreen}{8.00}}{8.00}
        & \teachergapcell{0.060}{0.015} & \teachergaprankcell{\textcolor{meanrankgreen}{7.00}}{6.00} \\

        LADD
        & \teachergapcell{5.85}{0.05} & \teachergaprankcell{\textcolor{meanrankgreen}{2.00}}{7.00}
        & \teachergapcell{22.29}{0.49} & \teachergapcell{29.58}{0.26} & \teachergapcell{0.87}{0.15} & \teachergapcell{3.82}{0.89}
        & \teachergaprankcell{\textcolor{meanrankgreen}{4.25}}{4.00}
        & \teachergapcell{0.26}{0.01} & \teachergapcell{0.86}{0.03} & \teachergaprankcell{\textcolor{meanrankgreen}{5.00}}{4.75}
        & \teachergapcell{0.023}{0.052} & \teachergaprankcell{\textcolor{meanrankgreen}{8.00}}{8.00} \\

        SenseFlow
        & \teachergapcell{5.80}{0.00} & \teachergaprankcell{\textcolor{meanrankgreen}{6.00}}{\textbf{1.00}}
        & \teachergapcell{\textbf{22.75}}{0.03} & \teachergapcell{29.27}{0.57} & \teachergapcell{0.91}{0.11} & \teachergapcell{3.92}{0.99}
        & \teachergaprankcell{\textcolor{meanrankgreen}{3.00}}{3.88}
        & \teachergapcell{0.26}{0.01} & \teachergapcell{0.87}{0.02} & \teachergaprankcell{\textcolor{meanrankgreen}{3.50}}{4.00}
        & \teachergapcell{\textbf{0.116}}{0.041} & \teachergaprankcell{\textcolor{meanrankgreen}{\textbf{1.00}}}{7.00} \\

        AYF (FastGen)
        & \teachergapcell{5.79}{0.01} & \teachergaprankcell{\textcolor{meanrankgreen}{7.00}}{3.00}
        & \teachergapcell{21.88}{0.90} & \teachergapcell{28.36}{1.48} & \teachergapcell{0.63}{0.39} & \teachergapcell{3.63}{0.70}
        & \teachergaprankcell{\textcolor{meanrankgreen}{6.75}}{5.50}
        & \teachergapcell{0.26}{0.01} & \teachergapcell{0.85}{0.04} & \teachergaprankcell{\textcolor{meanrankgreen}{7.00}}{5.50}
        & \teachergapcell{0.079}{0.004} & \teachergaprankcell{\textcolor{meanrankgreen}{3.00}}{\textbf{1.50}} \\

        DMD2
        & \teachergapcell{5.82}{0.02} & \teachergaprankcell{\textcolor{meanrankgreen}{3.00}}{5.00}
        & \teachergapcell{22.75}{0.03} & \teachergapcell{\textbf{29.89}}{0.05} & \teachergapcell{0.94}{0.08} & \teachergapcell{3.94}{1.01}
        & \teachergaprankcell{\textcolor{meanrankgreen}{\textbf{1.75}}}{\textbf{2.88}}
        & \teachergapcell{0.26}{0.01} & \teachergapcell{0.87}{0.02} & \teachergaprankcell{\textcolor{meanrankgreen}{3.50}}{4.00}
        & \teachergapcell{0.071}{0.004} & \teachergaprankcell{\textcolor{meanrankgreen}{4.00}}{\textbf{1.50}} \\

        \midrule
        \textbf{BasisFlow (ours)}
        & \teachergapcell{5.81}{0.01} & \teachergaprankcell{\textcolor{meanrankgreen}{5.00}}{3.00}
        & \teachergapcell{22.54}{0.24} & \teachergapcell{29.56}{0.28} & \teachergapcell{0.89}{0.13} & \teachergapcell{3.90}{0.97}
        & \teachergaprankcell{\textcolor{meanrankgreen}{3.75}}{4.00}
        & \teachergapcell{0.26}{0.01} & \teachergapcell{0.88}{0.01} & \teachergaprankcell{\textcolor{meanrankgreen}{2.00}}{3.00}
        & \teachergapcell{0.068}{0.007} & \teachergaprankcell{\textcolor{meanrankgreen}{5.00}}{4.00} \\

        \bottomrule
    \end{tabular*}
\end{table*}

\subsection{Abalation Study: Timing of GAN Loss Introduction}
\label{app:gan-timing}

We investigate the effect of introducing adversarial supervision at different training stages. We vary the GAN start step $T$ over $\{0, 500, 1000, 2000, 3000, 4000, 6000, 8000, 8500, 10000\}$ while keeping the student-update budget fixed at 12,000. All schedules are evaluated using on COCO 2014 30k. 

\begin{figure}[htbp]
    \centering
    \includegraphics[width=\linewidth]{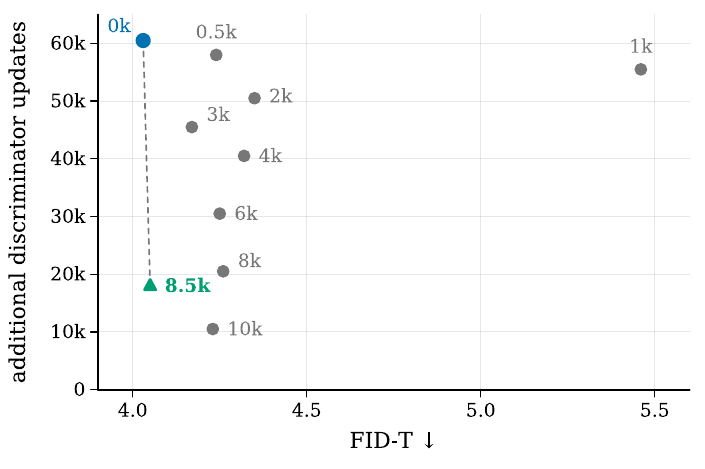}
    \caption{Effect of GAN introduction timing on teacher alignment and discriminator-update cost reported as FID-T and training iterations. Every student receives 12,000 updates. Starting GAN training at step 8.5k reduces discriminator updates by 70.2\% relative to starting at step 0, with a FID-T difference of 0.02.}
    \label{fig:gan-timing-appendix}
\end{figure}

As shown in \cref{fig:gan-timing-appendix}, delaying GAN training substantially reduces discriminator updates, thus improving the training efficiency, whereas COCO FID-T varies non-monotonically. Starting at step 8,500 requires 18,000 discriminator updates, compared with 60,500 when starting at step 0; they have only a 0.02 difference on FID-T with the $70\%$ training time reduction. In contrast, starting at step 1,000 uses 55,500 discriminator updates and yields FID-T 5.47, showing that more adversarial training does not necessarily improve teacher alignment. These results motivate the 8.5k schedule as a practical trade-off between teacher alignment and training cost. 

\section{Qualitative Results}
\label{app:qualitative-results}

\begin{figure*}[t]
    \centering
    \includegraphics[width=\textwidth]{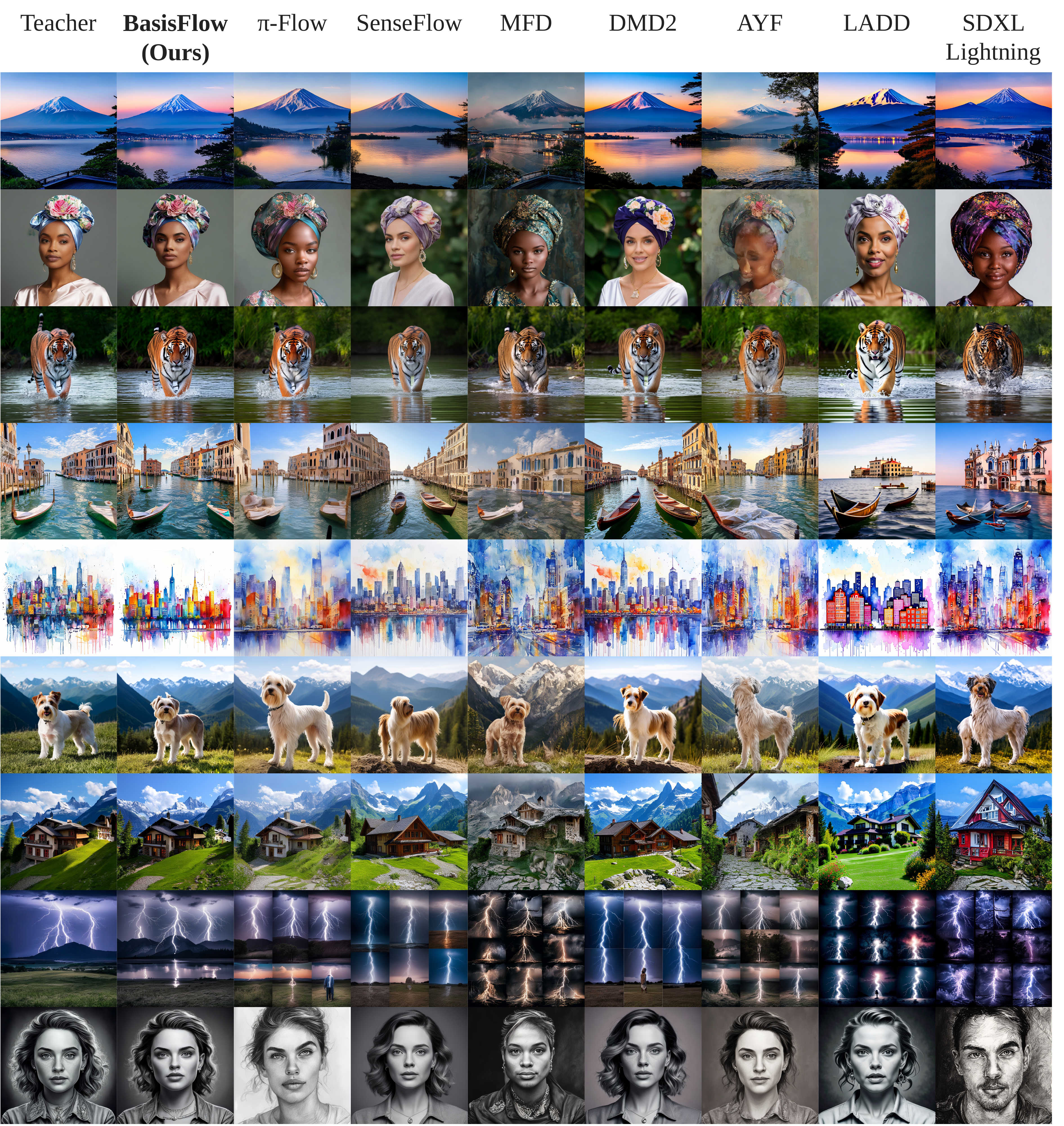}
    \caption{Qualitative Comparison on LAION prompts; the Basisflow shows higher alignment with the teacher}
    \label{fig:appendix-laion-qualitative}
\end{figure*}

\begin{figure*}[t]
    \centering
    \includegraphics[width=\textwidth]{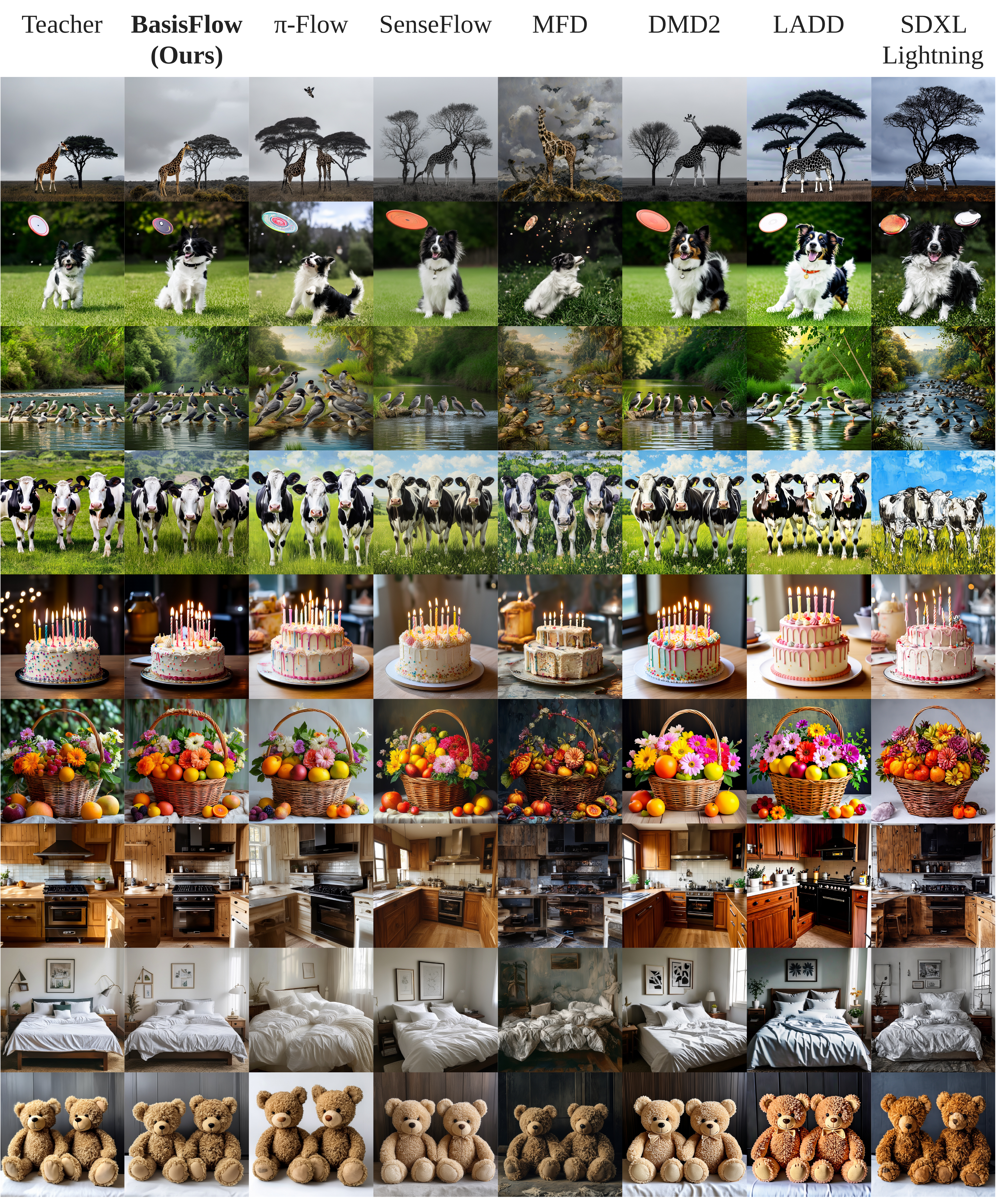}
    \caption{Qualitative comparison on COCO prompts.}
    \label{fig:appendix-coco-qualitative}
\end{figure*}

Additional qualitative results on LAION prompts and COCO prompts are shown in \cref{fig:appendix-laion-qualitative} and \cref{fig:appendix-coco-qualitative}. The First column shows the generated images by the teacher model, and the second one is our Basisflow model in 4 steps. And the rest columns show the outcome images produced by other competitors. We find that the distilled Basisflow shows good quality with the strongest alignment with the teacher model compared with other models.

\section{Limitations and Future Directions}
While BasisFlow demonstrates the effectiveness of  temporal-basis distillation, several directions remain  to be explored: (1) evaluating its generalizability  across more teacher models. (2) investigating alternative  standard temporal bases, such as Chebyshev and Legendre 
polynomials. (3) developing more effective optimization  strategies to eliminate the need for adversarial  supervision. (4) extending the proposed framework to other generative modalities, including video, audio, and 3D asset generation.

\end{document}